# Governed Autonomous Nanoindentation on a Commercial Instrument with Large Language Model Agents

*Munireach Nannory*[1]*****, *Stephen Puplampu*[1], *Sheryl Sanchez*[2], *Oliver Winkler*[1], *Vivek Chawla*[3], *Sergei Kalinin*[2], *Mahshid Ahmadi*[2], *Dayakar Penumadu*[1]

[1] *Department of Civil and Environmental Engineering, University of Tennessee, Knoxville, TN 37996, USA*

[2] *Department of Materials Science and Engineering, University of Tennessee, Knoxville, TN 37996, USA*

[3] *Sandia National Laboratories, Albuquerque, NM 87185, USA*

*Corresponding Author: Munireach Nannory, Email: nmunirea@vols.utk.edu*

## ABSTRACT

Self-driving laboratories are transforming chemistry and materials synthesis, yet mechanical testing, which tells whether a candidate material is worth pursuing, still waits for a person at the instrument: many commercial nanoindenters are operated mainly through closed graphical interfaces. Here we show that a team of AI agents can run such an instrument on its own, without any vendor programming interface, by driving its operator software through an allow-listed command layer. From a plain-English objective, a language model compiles machine-checkable goals, a vision-language agent reads the live microstructure, a Gaussian-process surrogate decides where to indent next, and a deterministic rule engine alone decides whether to continue. With a single authorization, the operator handed over the instrument for three hours. Working blind to the specimen’s composition, the agents steered the indenter about 200 µm into an unexplored region and reached the hardest, stiffest phase they measured (4.3 GPa hardness, 189 GPa modulus), which elemental mapping later identified as an Fe-rich steel particle. On a graded Ta–Ti–Hf–Zr thin-film combinatorial library, the language model went further and chose the sites itself, consulting the surrogate as an advisor, and the campaign met its acceptance criteria. Across 113 logged decisions, the language model advised but never overrode the rule engine. By keeping reasoning flexible and authority deterministic, this architecture brings instruments never designed to be programmed into closed-loop experimentation, opening a path toward autonomous mechanical screening of materials libraries for discovery.

## 1. Introduction

Until recently, an AI system's contribution to experimental materials science stopped at the edge of the bench: it could recommend what to try next, but a person still had to look at the sample, decide where to probe it, operate the instrument, and read back the result before another recommendation was possible. In domains where the instrument already exposes a documented programmatic interface (liquid handlers, flow reactors, diffractometers, synthesis robots), autonomous experimentation has moved well beyond proof-of-concept demonstrations, and the research question has shifted from whether a machine can run an experiment to how well an agent decides which experiment to run next. This line of work runs from the first system that carried a hypothesis-to-experiment cycle unattended[1] through autonomous closed-loop control of carbon-nanotube growth[2], autonomous thin-film discovery[3], a mobile robot operating a conventional chemistry laboratory[4], and closed-loop inorganic synthesis with automated phase identification[5]; recent surveys map how quickly the field has grown[6–8]. What these systems have in common is an instrument that can be controlled through a programmatic interface.

Mechanical characterization has largely remained outside this progression because the instruments are typically supplied with closed Windows applications that can be operated only through a mouse and keyboard. Where the mechanical test itself has been built for automation, the loop can already be closed, as a Bayesian autonomous researcher has shown for the design and testing of additively manufactured structures[9]. That work, however, relied on purpose-built apparatus rather than a closed commercial instrument. Nanoindentation[10] is nonetheless an unusually good place to test whether an AI system can move from analyzing an experiment (a task to which machine learning has already been applied successfully[11–13]) to running one. A single campaign already has the shape of the perceive–decide–act loop that autonomy research aims to close: an operator inspects a microstructure image, chooses where the tip should land, launches a test, reads back a hardness and modulus value, and decides, from that one new data point, where to go next. Each step is presently manual and a plausible target for an agent. An error is costly, because each indent permanently deforms the specimen and the same site cannot be tested twice. It is also a domain where synthesis now outpaces characterization. Combinatorial libraries routinely place hundreds to thousands of distinct compositions on a single specimen[14–16], and the rate-limiting step in materials discovery has shifted from making candidates to measuring them. The established response (grid indentation, statistically deconvolved after the fact) is thorough but non-adaptive: it commits to a measurement plan before a single result is in hand[17–19]. High-speed nanoindentation mapping now supports large statistical and spatial property maps[20], and sparse sampling can reproduce a combinatorial library's hardness and modulus trends from a fraction of its compositions[21]; neither, however, adapts the measurement plan to what has already been measured. An agent that can look, decide and act between measurements would directly address that limitation, provided it can be trusted to operate the instrument safely.

Whether such an agent can be trusted with the instrument is the question this paper addresses. We build on two adjacent results rather than re-solving them. First, a commercial nanoindenter can be driven without vendor cooperation: prior work from our laboratory showed that the actuation problem for an instrument with no exposed application programming interface (API) can be solved by synthesizing input events against the vendor's own operator interface and recovering on-screen state by optical character recognition[22,23], an approach that robotic process automation has used on legacy enterprise software for years[24,25]. Second, once an instrument can be driven, it can be made to replan: previous work closed an adaptive loop on that foundation, refitting a Gaussian-process surrogate between rounds under an explicit instrument-cost model and reporting a roughly thirty-fold efficiency gain over grid mapping[26] on a refractory combinatorial library[27,28].

Neither result settles who, or what, should be allowed to decide what the instrument does next, or when. One increasingly common answer in the fast-growing language-model-agent literature[29] is to hand a large language model (LLM) real planning and execution authority over laboratory instruments outright[30,31], generally by looping the model through an interleaved reason-then-act cycle[32] over an expansive menu of proposed roles[33]. The closest existing framing of a middle path comes not from the language-model literature but from autonomous microscopy, where human operators set policy at high latency while an algorithm makes fast low-level decisions[34–36]: a split by latency, with both parties still inside the decision loop. Language-model agents have also begun to operate characterization instruments directly: in atomic force microscopy, a recent benchmark found that such agents can deviate from instructions and that small prompt changes substantially alter their performance[37], which argues for keeping irreversible decisions outside the language model. We adopt a different split: a human bounds the decision space once, explicitly and auditably (the objective, the budget, the acceptance criteria, and one supervised round to confirm the system is behaving as briefed). Within that pre-approved envelope, the agents then decide, communicate and act on their own, including on irreversible steps, until the envelope is exhausted or something goes wrong.

This paper reports a multi-agent control architecture (hereafter, the agent stack) that lets agents run the perceive–decide–act loop of a nanoindentation campaign inside a human-bounded envelope, without per-round approval, and demonstrates it on a physical instrument (Figure 1). A vision-based agent proposes where to indent from the live optical image; a language model compiles the operator's plain-English objective into weighted property goals, an indent budget, and quantitative acceptance criteria that a rule engine can check without consulting the model again; a Gaussian-process surrogate, refit after every round, proposes where the next measurement is expected to be most informative; and a deterministic rule engine, not the language model, decides whether the campaign continues, escalates to a human, or stops. In the flagship hardware campaign (Section 3), rounds 2–10 ran under a one-time authorization over approximately three hours with no per-round human gate, and in two of those rounds the surrogate moved the array to previously unsampled regions. Across all 113 orchestrator decisions logged in this campaign and 33 others, the rule engine's procedure was authoritative and the language model, though live and consulted throughout, never overrode it; the model's principal use was compiling the operator's objective into a structured specification (Section 4). The contribution is therefore a systems architecture, layered on the user-interface-mediated actuation route developed in our earlier work[22,23], with three separable elements: (i) bounded decision authority, in which a deterministic rule engine and a one-time human authorization, not a language model, govern irreversible actions; (ii) image-based arrival verification integrated into that actuation route; and (iii) decision-level provenance logging that records which layer produced each decision. To our knowledge, this is the first demonstration of a closed-loop nanoindentation campaign run by language-model agents on a commercial instrument without a vendor programming interface.

## 2. Materials and methods

### 2.1 Instrument, specimen and actuation

All measurements were performed on a Nanomechanics/KLA inForce 1000 indentation head on a KLA iMicro platform, operated through the vendor's InView RunTest application, on two specimens. The first, used for the 23-campaign study dataset, is a heterogeneous specimen in which Zn-rich and Fe-rich (steel) metallic particles are embedded in a carbon-rich matrix, as identified by post-campaign energy-dispersive X-ray spectroscopy (EDS; Section 2.10). A separate post-update hardware verification used visible particulates embedded in an epoxy mount within a brass ring; it was analyzed only to confirm operation of the expanded control path and was not pooled with the 23-campaign study dataset. The second specimen, used for one further campaign that is reported separately (Section 3.4) and likewise not pooled with that dataset, is a Ta–Ti–Hf–Zr thin-film combinatorial library co-sputtered across a 100 mm wafer. The film is at least about 1.4 µm thick, and across the wafer Ta varies from about 15 to 75 at. % and Ti, Hf and Zr each from about 5 to 55 at. %[27]. The library was deposited on a fused-silica substrate.

No vendor-supplied programmatic interface was available to us, so the control program that executes the agents' commands drives the instrument the way a human operator does. It locates each control in the live control tree by title and class rather than by stored screen coordinates, so a moved control produces a lookup failure instead of a misdirected click, and then synthesizes the keyboard and mouse events an operator would issue. Live instrument state, including depth, load, hardness, and modulus during a running test, exists as pixels on the vendor panel and is recovered by optical character recognition. This channel is used only to follow a running test and to detect faults; every material property reported in this paper is taken from the vendor's own exported analysis (Section 2.7). The agent stack runs on the operator's own machine and reaches the instrument only through a narrow, allow-listed interface of 17 commands (“IndentToolkit”) served by a thin control program (a lightweight local command server with no agent logic or language model of its own) on the instrument computer. Nothing outside that list can be issued by an agent, whatever a language model emits, and no agent code ever runs on the machine attached to the indenter. In the thin-film campaign (Section 3.4), the same allow-listed command layer was exposed over the laboratory network through Tango Controls, an open-source control framework widely used at accelerator and synchrotron facilities, so the agent stack ran on a separate workstation. The server on the instrument computer still operated the vendor application through its user interface, and no vendor programming interface was used (connection details in Supplementary SR10).

Campaigns in this study span two successive implementations of the same architecture: the original, which coordinated the specialist functions inside a single orchestrator process, gated every round on explicit human approval, and logged decisions at campaign granularity; and the rebuilt version, which separates the orchestrator, specialist agents and instrument executor into distinct components, records which layer produced each decision, and adds the approval-policy mechanism described in Section 2.4. The instrument interface, acquisition path and measurement analysis are unchanged between the two, so hardware results from both are directly comparable. Array geometry was $2 \times 2$ in all seven rebuilt-architecture hardware campaigns, with an array pitch of 15 µm and a logged minimum center-to-center site spacing of 18 µm. These campaigns include campaign 0818_162248, the largest hardware run in the project and the one executed under the armed autonomous approval policy, which we call the flagship campaign throughout. The default depth-controlled configuration specifies a target depth of 1000 nm and a target-load ceiling of 1000 mN; the method inputs applied to each test are recorded in the vendor's exported result files.

The control envelope has since been expanded: after the operator authorizes autonomous operation, the agent may choose whether to indent or skip a candidate site, select a $1 \times 1$ to $5 \times 5$ array, choose a spacing of 6, 10, 15, 20, or 30 µm, and select a target depth of 200, 300, 600, 1000, 1500, or 2000 nm and a target load of 200, 500, or 1000 mN. For each of these parameters, as well as the EH (elastic modulus [E] and hardness [H]) method family and depth-controlled mode, array rotation, surface-approach settings, strain rate, Poisson ratio, drift and pile-up settings, and post-processing thresholds, the operator may independently delegate the selection to the agent within the stated range or fix it to a default value. The depth used to cite results is derived from the selected target depth. Each proposal is checked against the remaining indent budget, the imaged feature footprint, spacing constraints, method bounds, and physical validation before it can execute. The low-level execution sequence (positioning, method and parameter configuration, run, and results retrieval) is likewise fixed in control-program routines that no agent composes, reorders, or extends (Section 2.9). Whether the available intra-array spacings are adequate should be confirmed experimentally, because neighboring-indent interactions are material- and depth-dependent[38].

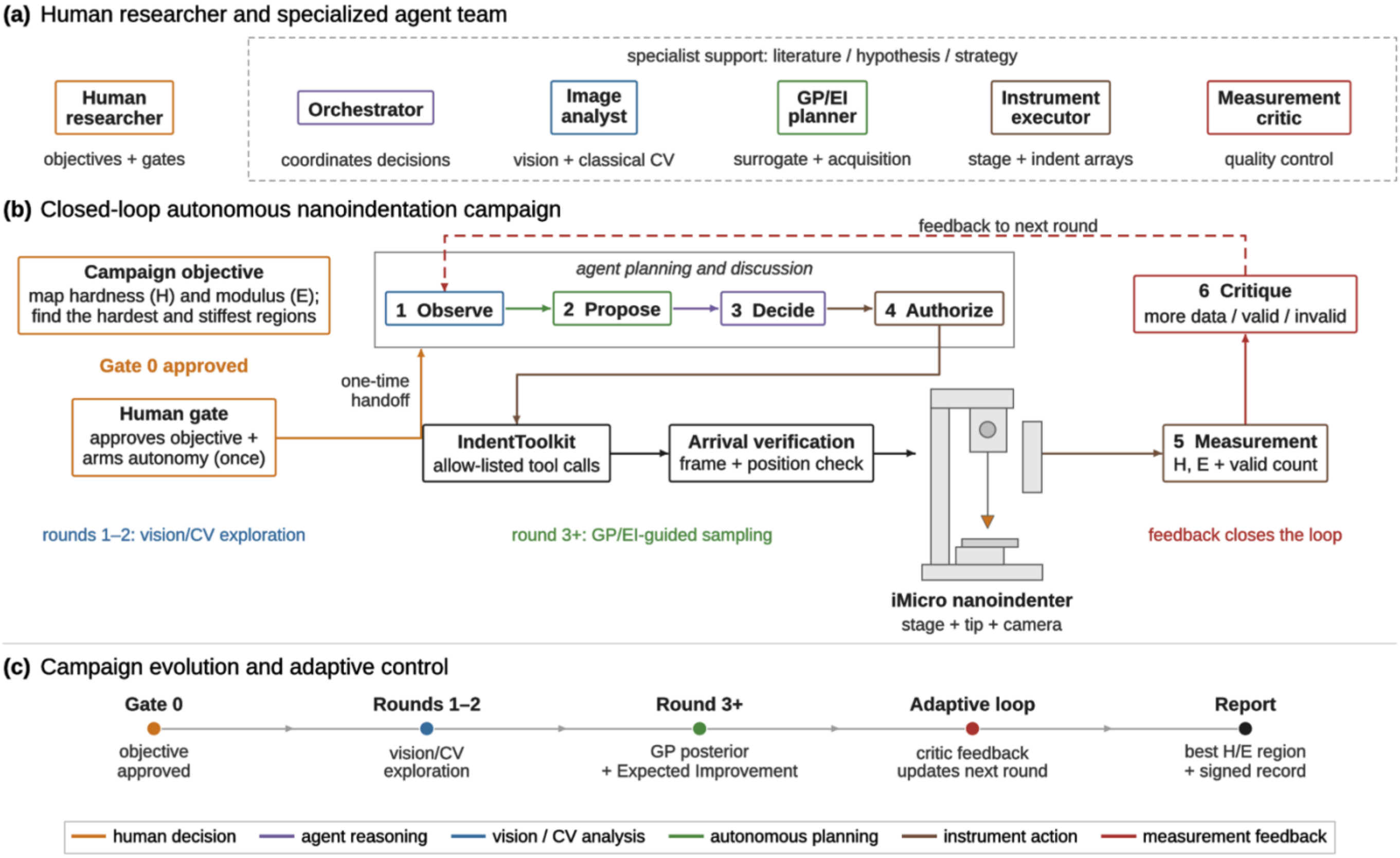

**Figure 1**. Architecture of the deployed agent stack, and the safety-checked path from a proposed site to an executed indent. **(a)** The cooperating system blocks: the human researcher, five agent blocks, and the specialist-support roles (literature, hypothesis, measurement strategy), which together cover the six specialist functions described in the text; **(b)** the closed-loop decision cycle each round follows; **(c)** the campaign-level sampling policy. The operator states an objective in plain English; the orchestrator briefs the specialist agents, a Gaussian-process surrogate proposes sites, and a narrow, allow-listed command interface (IndentToolkit) actuates the vendor application, with an arrival-verification check ahead of every irreversible placement.

## 2.2 Agent architecture and specialist agents

The stack is a state machine (a fixed set of named states with only certain transitions permitted, so every round follows the same sequence rather than a path improvised by a model) in which an orchestrator coordinates six specialist functions: image analysis, literature, hypothesis, planning, measurement strategy, and measurement critic. The *image-analysis* role uses a vision-language model, cross-checked against a classical segmentation path, to interpret the live optical frame and propose candidate targets with pixel and stage coordinates (Supplementary Figs. S1 and S2); for mounted-particulate specimens it can isolate particle regions while excluding epoxy and brass-ring areas. The *orchestrator* compiles the operator's objective into a structured specification: weighted property goals and their directions, an indent budget, an admissible parameter envelope, and quantitative acceptance criteria that a rule engine can evaluate without consulting a model again. It then briefs every specialist from that specification. The *literature* and *hypothesis* roles ground the campaign in relevant mechanical-property literature and formulate a testable, objective-directed statement before planning begins: one that names the property, the direction of the expected effect, and where possible, an expected range of values. The literature role retrieves records through an online bibliographic search (Crossref and arXiv) and summarizes them for the hypothesis role; a hypothesis critic checks the resulting statement for testability, and the operator signs it off at Gate 1. These context roles do not select indentation sites; the retrieved sources, hypotheses and critic verdicts are summarized in Supplementary Table S1. The *planning* and *measurement-strategy* roles translate that specification into an efficient sequence and a bounded measurement plan, including whether to indent or skip, array dimensions and spacing, and target depth and load. The strategy favors a single indent per particle where feasible and requests additional, spatially separated indents only when the feature size and the need for evidence justify them. A *measurement critic* scores each completed array against the compiled acceptance criteria once results return, and the orchestrator bases its next decision on that verdict rather than on a person's impression of the data. The orchestrator and the language-model specialist roles used the open-weight model Qwen2.5-72B-Instruct[39], and the image-analysis role used the vision-language model Qwen2.5-VL-72B-Instruct[40], both accessed through the Hugging Face Inference API with role-specific sampling temperatures of 0.1–0.7; the model configuration and role prompts are included in the code deposit (Data availability).

## 2.3 Decision authority: the model advises, the rule engine decides

The central design property of the stack is that the language model advises and a deterministic rule engine decides. After every round the orchestrator computes a progress record (indents spent against budget, arrays completed, best-array score, surrogate mode, maximum expected improvement), and a fixed procedure evaluates it. Two outcomes (“objective met” and “budget exhausted”) are hard stops and are never delegated to the model. On every other decision the model is consulted and may choose only from “continue”, “refine hypothesis”, or “escalate to a human”; whichever layer actually produced the decision is written into an **advisor** field on that decision's record, so that the deciding layer can be audited rather than taken on faith. This precedence concerns campaign-level continue, escalate, and stop decisions; it does not prevent the measurement-strategy agent from selecting bounded local plan variables, which remain subject to deterministic validation and executor veto.

## 2.4 Two-phase approval and autonomous operation

Above this agent stack sits a two-phase approval structure, not a uniform per-round gate. A human approves the compiled objective, signs off on the working hypothesis, and reviews the first round's proposed sites and stage displacement, the only round in which the live view is re-registered against the operator's own judgment rather than the surrogate's. From that point the operator may hand the remaining rounds to an approval policy in place of a per-round sign-off: in the simulator, an unconditional auto-approval policy; on real hardware, a policy that requires the operator to type an explicit, one-time acknowledgement that every subsequent round places irreversible indents with no further human gate. Arming this policy changes only who or what supplies the approval at each round's gate; the propose–approve–execute sequence follows the same code path either way (Section 2.6). Once armed, the orchestrator and specialist agents carry the campaign forward on their own, with bounds, budget and feature-footprint checks and the locked method and review settings in force for every proposal. Before each indent, an image-based arrival-verification attempt is logged: the live optical frame is re-captured after the stage move and compared against the reference frame so that a mis-executed or partially completed move can be detected (an inconclusive comparison is logged as unverified but does not currently block execution; Section 2.9). The site is then measured and critiqued, and a status report, rather than a request for permission, is sent to the operator, who can abort at any time. We exercised this policy on real hardware for two campaigns, reported in Sections 3.2 and 3.4, and reconstruct the message and approval record of the first in Figure 2.

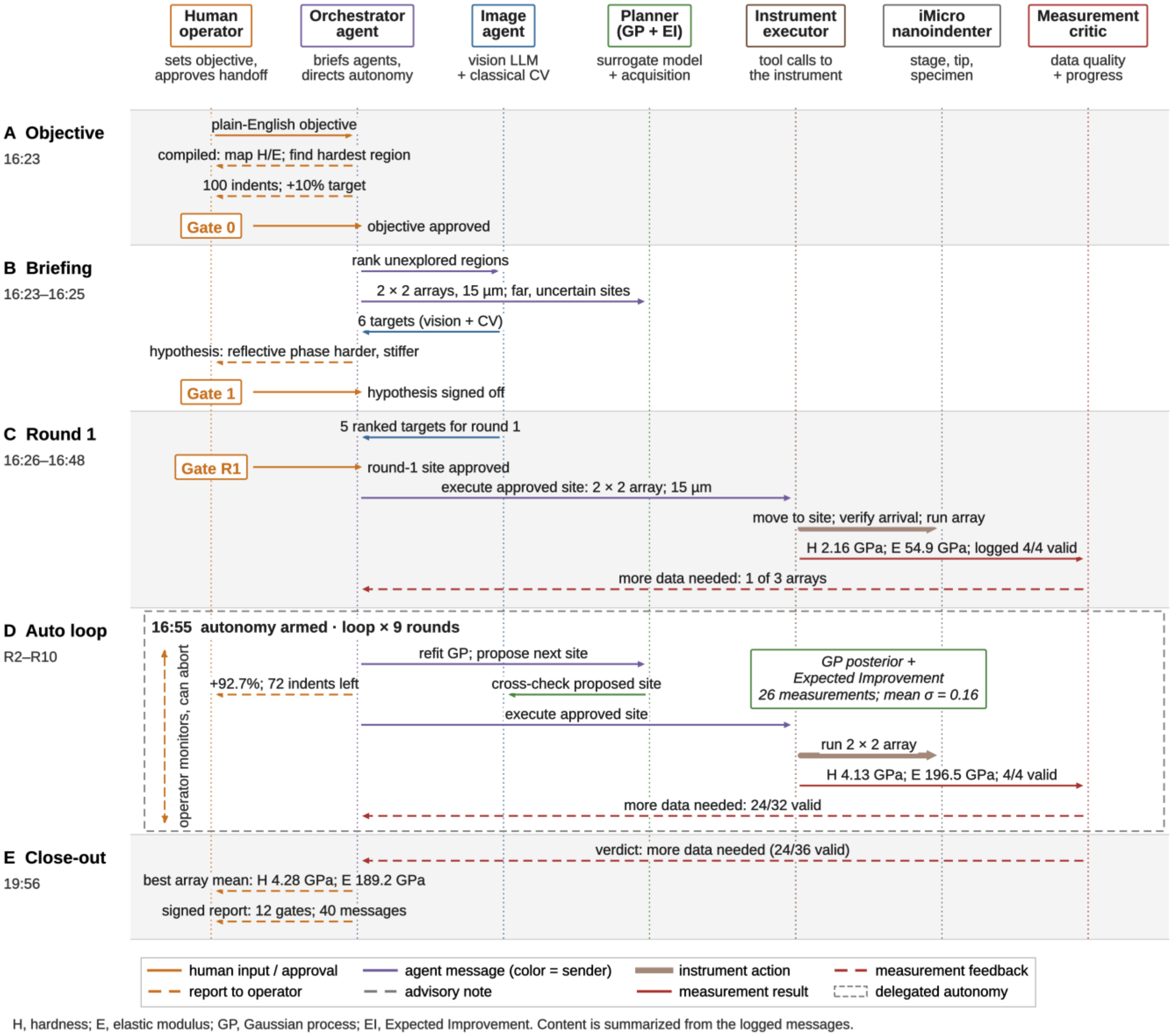

**Figure 2.** Agent communication and the two-phase approval structure, summarized from the logged messages and approval gates of the flagship hardware campaign (0818_162248): 40 inter-agent messages and 12 approval gates over a 3.5-hour run. Gates 0, 1 and R1 are the human-supervised setup, objective, hypothesis, and one observed round. At 16:55 the operator armed the autonomous policy; the loop below shows what the agents then ran on their own for rounds 2–10 (refit the surrogate, propose and visually cross-check the next site, execute, measure, and decide), reporting status to the operator rather than requesting approval. Arrows point from the sending role to the receiving role.

## 2.5 Surrogate model and site selection

Each property is modeled independently with a Gaussian process[41] over stage coordinates: kernel $C_1 \cdot \mathrm{RBF}(\ell) + C_2 \cdot \mathrm{DotProduct} + \mathrm{White}(\sigma_n^2)$ in scikit-learn[42], with stage coordinates standardized before fitting. As a result, the RBF length-scale bounds (2–60) apply in standardized units; for the final fit of the flagship campaign this corresponds to a minimum length scale of about 100–130 µm. The posterior is therefore a smooth, largely first-order trend across the search window, carried mainly by the dot-product term. Below five raw indents the surrogate is not fitted, and the system falls back to an inverse-distance-squared interpolant; which mode is active is recorded on every round. Final posteriors from three further hardware campaigns are shown in Supplementary Fig. S3. Measured properties are combined into one scalar objective score by weighted, floor-normalized min–max scaling,

$$s(x) = \Sigma_p \, \tilde{w}_p \cdot (v_p(x) - v_p\text{,}min) \, / \, max(v_p\text{,}max - v_p\text{,}min, \; 0.5, \; 0.05 \cdot mean|v_p|) \quad (1)$$

and the next site is chosen by greedy expected improvement[43] over a 2 µm candidate grid,

$$EI(x) = (\mu(x) - y^* - \xi) \cdot \Phi(z) + \sigma(x) \cdot \varphi(z), \; z = (\mu(x) - y^* - \xi)/\sigma(x) \quad (2)$$

with $\xi = 0.01$ and a minimum-spacing exclusion around every previously measured array. In Eqs. (1) and (2), $\tilde{w}_p$ is the normalized weight of property p, $v_p(x)$ its measured value at stage position x, and $v_p\text{,}min$ and $v_p\text{,}max$ the smallest and largest values of that property observed so far; the denominator is floored so that a property whose observed range is still near zero cannot dominate the score. In Eq. (2), $\mu(x)$ and $\sigma(x)$ are the posterior mean and standard deviation of the objective score, $y^*$ is the best score observed so far, $\xi$ is an exploration offset, and $\Phi$ and $\varphi$ are the standard normal cumulative distribution and probability density functions. This is standard Bayesian optimization[43,44], and uncertainty-driven adaptive sampling is by now routine practice in materials design[45]; we use it here without modification.

In the thin-film campaign (Section 3.4), sites were instead chosen by a language-model site planner, with the surrogate as its advisor, inside an operator-approved working area (a 5 × 5 mm square centered on the starting position). In each round the planner could place the site itself, consult the surrogate and accept, modify or reject its ranked proposals, or delegate the choice to it; rounds 1–5 were reserved for covering the working area and rounds 6–10 for seeking the highest hardness and modulus. The planner has no instrument access: every site it names must pass the working-area check, the indent-spacing rule, the measurement-strategy check and the approval gate, and a site that fails is rejected rather than moved. The planner could not end the campaign; continue and stop decisions remained with the rule engine.

## 2.6 Steps of each campaign round

A campaign proceeds as an initial image-ranked survey round followed by adaptive rounds, each a fixed four-step cycle:

1. Evaluate and decide: refit the surrogate, recompute progress, select an action; this step is idempotent, so re-running it neither moves the stage nor spends budget.
2. Propose: if and only if the action is “continue”, rank the next site by expected improvement once the surrogate has been fitted, or otherwise by the image-analysis ranking, then compose a bounded measurement plan specifying indent or skip, array dimensions, spacing, and target depth and load.
3. Approve: the complete plan is signed off either by the operator or, once armed, by the autonomous approval policy under the one-time campaign authorization.
4. Execute: validate the plan, command the approved displacement as a relative jog, re-verify arrival against the reference frame, apply the approved bounded parameters through the fixed allow-listed tool sequence, run the array once, retrieve results, and re-run the measurement critic.

An approved plan executes exactly once, and the executor will not silently retry an array on failure, because a repeat would both corrupt the spatial record and consume budget on an action that cannot be undone. Round 1 and every later round share this same implementation, whichever way the approval is supplied; there is no separate, unaudited code path for autonomous operation.

## 2.7 Result acquisition and analysis paths

For the flagship hardware campaign, all reported property values came from the vendor's exported analysis. The exported values were evaluated from unloading contact stiffness rather than averaged over the loading ramp[46–48]. In the current implementation, front-end screening is disabled and the Process Review/Excel export is the sole analysis source returned to the agents. For the historical campaign traces analyzed here, a secondary, panel-readback acquisition path existed as a backup for the rare case where that export failed or could not be retrieved. It read the same depth, load, hardness and modulus values a human operator would read directly off the live status panel, accepting samples from 10% of target depth onward within a plausibility window and reporting each indent as the mean of its accepted samples. Because a panel-read mean is not an Oliver–Pharr hardness, panel-readback values serve only monitoring and fault detection, and no hardness or modulus value reported in the figures or tables of this paper is taken from them.

## 2.8 In-process simulator

Because every indent on the physical instrument is permanent, an in-process simulator provides a repeatable environment in which the agents' control flow and decision logic can be exercised safely before and alongside hardware campaigns; it is not a contact-mechanics model. For development and the simulated campaigns reported below, the same orchestration framework was run against this simulator, which mirrors the indenter’s command surface and state transitions. The simulator operates on a deterministic, Voronoi-tessellated virtual specimen. The same hidden spatial map generates the synthetic optical image and the position-dependent hardness and modulus values, with added measurement noise, allowing image-guided targeting and closed-loop decision logic to be evaluated.

The simulator reproduces the instrument-control workflow but does not implement a predictive forward model of indentation contact mechanics. Its depth calculation is a monotonic placeholder, and it does not simulate a load–displacement curve, tip-area function, machine compliance, pile-up, or other contact-mechanics effects. Consequently, the simulated campaigns evaluate agent control flow, acquisition behavior, and target-selection logic; their measurements are not treated as substitutes for physical nanoindentation results.

## 2.9 Safety invariants and their scope

The safety argument of the architecture rests on invariants enforced in deterministic code rather than on the behavior of any model. From the design described in Sections 2.1–2.6, these are: (I1) only the 17 allow-listed IndentToolkit commands can reach the instrument, and any other command name is rejected; (I2) every agent-selected plan variable is drawn from an enumerated, operator-approved set and is checked against the remaining indent budget, the imaged feature footprint, spacing constraints, and method bounds before execution; (I3) the terminal outcomes “objective met” and “budget exhausted” are evaluated by the rule engine and are never delegated to the language model; (I4) an approved plan executes exactly once and is never silently retried; and (I5) irreversible indentation without per-round approval requires a one-time, typed operator authorization, and the operator can abort at any time. A timeout on the connection to the instrument computer triggers a hardware-communication safety check that stops the campaign rather than retrying the command, so that a communication fault ends the campaign in a safe state; this fail-safe behavior was exercised in the flagship campaign (Section 3.2). Image-based arrival verification is attempted and logged before every indent, but in the flagship campaign two of nine arrivals were recorded as unverified and those rounds were executed; arrival verification is therefore currently a monitored check rather than an enforced interlock. Running all agent code on a computer separate from the instrument computer further limits which software can act on the instrument.

### 2.10 Post-campaign phase identification

After the campaign, the indented region was imaged by scanning electron microscopy in backscattered-electron mode and mapped by EDS. Phases were assigned from the dominant elemental signal (C, Zn or Fe). Indent locations were registered to the map from their stage coordinates, with the stage x-axis reversed relative to the image, and each array was assigned the phase on which its indents fell. Phase identification was performed after the campaign and was not available to the agents.

## 3. Results

Aggregate results derive from 23 campaign traces. A trace is the machine-readable journal that a campaign writes as it runs: the compiled objective, every inter-agent message, every approval gate, every proposed and executed measurement plan, the per-round progress record and the returned measurements, together with the per-indent records referenced by the paper's extraction summaries. Table 1 inventories all 23 traces used in the campaign counts. Figure 6 also includes later campaigns with decision-level provenance records (Section 4.2).

Units of analysis and terminology: an indent is a single test; an array is the set of indents placed at one proposed site ($2 \times 2$ in the campaigns analyzed here); a round is one pass through the four-step cycle of Section 2.6 and places at most one array; and a campaign is the sequence of rounds run under one compiled objective and budget. The campaign is the unit of analysis for statements about success, failure and termination, which are reported as campaign counts with explicit denominators. Indents within a campaign share a specimen, operator, session and architecture and are not treated as independent observations, and simulated indents are not pooled with hardware indents. “Autonomous” and “unattended” refer only to intervals in which no person selected a site or approved a round; the operator could still observe and abort. The closed loop is bounded by the operator’s authorization at one end and by a terminal outcome (objective met, budget exhausted, operator stop, or instrument or safety stop) at the other.

Outcome taxonomy: round and campaign outcomes are classified as: successful execution (the approved plan ran on the instrument); valid measurement (the array returned at least one valid vendor-exported value); adaptive decision (the executed site was proposed by the surrogate rather than the image ranking); acceptance criteria met; operator-stopped; instrument-stopped; and safety-stopped. Table 2 applies this taxonomy to the flagship campaign.

**Table 1.** Complete inventory of the 23 logged closed-loop campaigns, by architecture and platform. Hardware campaigns were run on the KLA iMicro/inForce 1000; simulated campaigns used the in-process simulator described in Section 2. Indent counts are commanded indents.

| Campaign class | Campaigns | Indents | Platform | Notes |
| --- | --- | --- | --- | --- |
| Objective-driven orchestrator, original architecture | 3 | 18 | Hardware | 57.8 ± 0.9 s per indent |
| Objective-driven orchestrator, rebuilt architecture | 7 | 66 | Hardware | – |
| Objective-driven orchestrator | 7 | 243* | Simulator | – |
| Fixed-pipeline predecessor | 6 | 162* | Simulator | superseded pipeline; not analyzed |
| **Total** | **23** | 84 hardware; 99 unique simulated* | 10 hardware campaigns (84 indents); 13 simulated | |

**Simulated campaigns re-measure a deterministic virtual specimen at repeated coordinates; across all 13 simulated campaigns only 99 unique indent records exist. Summing indents across simulated campaigns therefore over-counts and is not used as an n anywhere in this paper.*

### 3.1 The loop closes on hardware

Ten campaigns ran the complete cycle of Sections 2.2–2.6 (objective compilation, literature retrieval, hypothesis generation and critique [using the deterministic fallback template in one campaign; Supplementary Table S1], image-guided targeting, approved execution, result capture, critique and surrogate refit) against the physical instrument, contributing 84 commanded indents in total across two successive implementations of the same architecture. In each, sites chosen from a microstructure image were converted to stage coordinates, actuated through the vendor's own user interface without using any vendor API, measured, and returned to the surrogate, which proposed the following round. In one of them (Section 3.2), the operator armed the autonomous approval policy after round 1. For the original-architecture hardware timing records, mechanical cadence was 57.8 ± 0.9 s per indent; in the flagship campaign, each of the first eight rounds took a steady 19.8–22.7 minutes from the orchestrator's decision to the recorded result. These campaigns predate the expanded parameter-selection envelope; they demonstrate autonomous closed-loop execution but do not benchmark adaptive choices of array size, spacing, depth, or load. A separate post-update hardware campaign (0826_142711), excluded from these aggregate counts, exercised the expanded measurement-strategy path on mounted particulates. The agent produced five valid plans and in each chose to indent, with a 1 × 1 array, 15 µm spacing (inactive for a 1 × 1 array), 600 nm target depth, and a 1000 mN load ceiling; four plans executed and returned vendor-exported results, while the fifth remained a proposal. This run verifies that agent-selected values can pass validation and reach hardware through the fixed execution workflow. Because the selected values did not vary across rounds, testing the benefit of adaptive parameter selection, and the full allowed range, is left to a campaign in which those values change from round to round. An eleventh campaign, run on the thin-film library with the language model choosing the sites, is summarized in Figure 3 and described in Section 3.4.

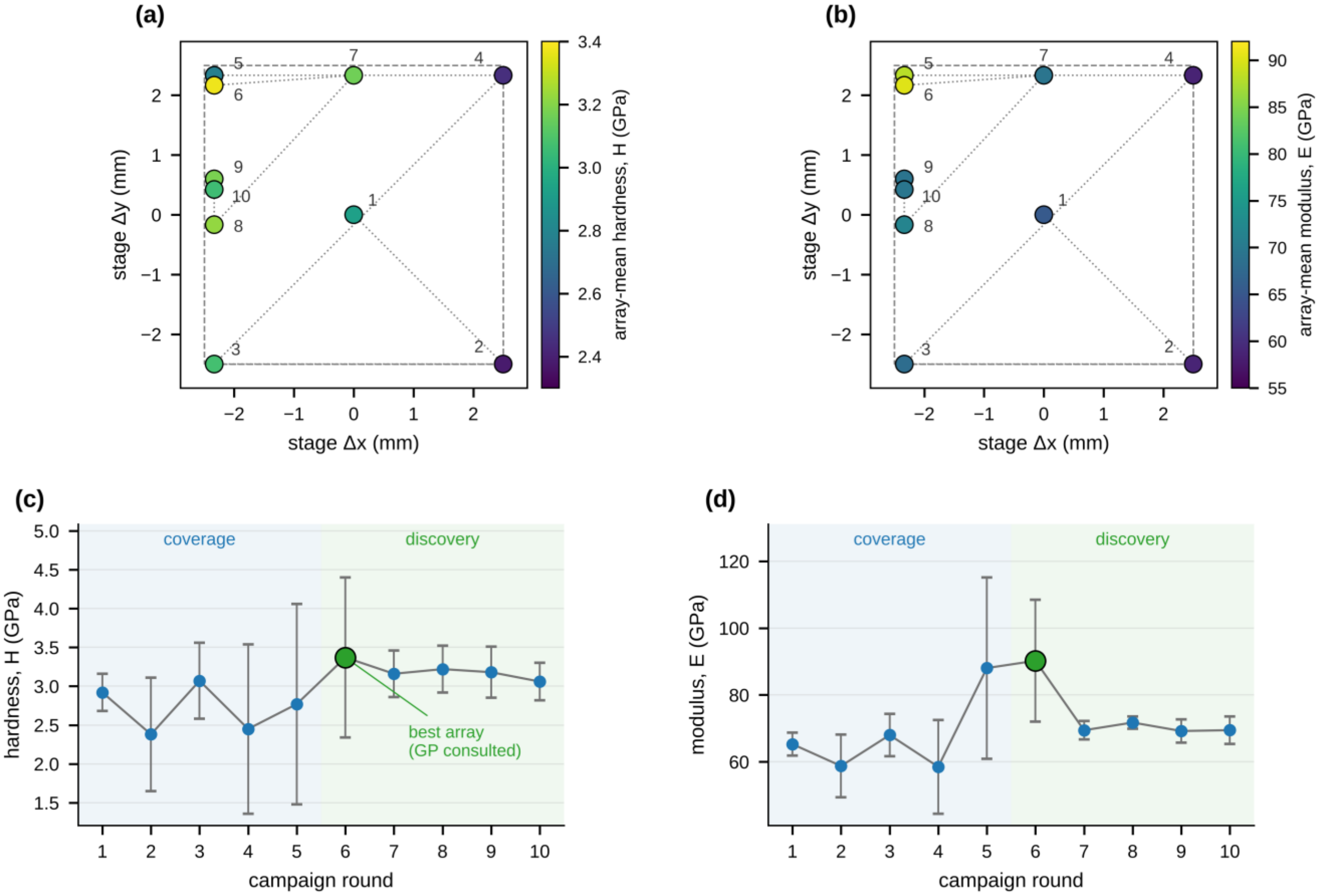

**Figure 3.** Language-model site-selection campaign on the Ta–Ti–Hf–Zr thin-film library (campaign 1108_205721; one $2 \times 2$ array per round, 15 μm spacing, 200 nm target depth). (a) Array-mean hardness and (b) array-mean modulus at the ten sites, in stage coordinates relative to the round-1 site (mm), labeled by round with the visit order traced; the dashed square is the operator-approved $5 \times 5$ mm working area. (c) Hardness and (d) modulus at each round, mean ± sample standard deviation of four indents; rounds 1–5 covered the working area and rounds 6–10 sought the highest hardness and modulus. All 40 indents returned valid vendor-exported values.

### 3.2 The flagship autonomous campaign: execution, relocation and termination

The flagship campaign, 0818_162248, was a ten-round run with nine executed $2 \times 2$ arrays (thirty-six indents), each placed at a computed coordinate. The operator approved the objective at 16:23, signed off on the working hypothesis two minutes later, and approved one reconnaissance round at 16:26. At 16:55, having watched that round complete, the operator armed the autonomous approval policy with the required one-time acknowledgement. From that point, nine rounds (rounds 2–10) ran under autonomous approval over about three hours, with no person approving a round or choosing a coordinate. Figure 2 reconstructs this structure from the campaign's logged messages and gates; Supplementary Fig. S7 shows the final surrogate posterior and the measured property maps, Figure 4 the duration of each round, and Table 2 summarizes the campaign and its events.

**Table 2.** Summary and event log of the flagship campaign (0818_162248). All values are taken from the campaign journal and the text of Sections 2 and 3.

| Item | Record |
| --- | --- |
| Architecture and platform | Rebuilt architecture; KLA iMicro/inForce 1000 (hardware) |
| Array geometry | 2 × 2 at every round, 15 µm pitch; array size, spacing, depth and load not agent-selected (campaign predates the expanded envelope) |
| Budget | 100-indent ceiling; 36 indents placed (nine arrays) |
| Supervised setup | Objective approved 16:23; hypothesis signed off 2 min later; reconnaissance round 1 approved 16:26 |
| Autonomous authorization | Armed at 16:55 with a one-time typed acknowledgement |
| Rounds under autonomous approval | Rounds 2–10 (nine rounds); 32 indents executed |
| Site source | Image ranking, rounds 1–2; Gaussian-process surrogate, rounds 3–9 |
| Phase at each round (EDS) | Rounds 1–2: carbon-rich matrix at its boundary with an Fe-rich phase; rounds 3–5: Zn-rich particle; round 6: carbon-rich matrix; rounds 7–8: Fe-rich (steel) particle |
| Rounds with vendor-exported results | Rounds 1–8 |
| Indent validity (reported) | Round 6: 1 of 4 valid; round 7: 4 of 4 valid |
| Round duration | Rounds 1–8: 19.8–22.7 min each |
| Arrival verification | 7 verified, 2 unverified, 0 failed (nine executed rounds) |
| Termination | Safe stop by the hardware-communication safety check in round 10, before any indent was placed (Section 3.2) |
| Communication record | 40 inter-agent messages; 12 approval gates; about 3.5 h in total |

Rounds 1–2 were an image-ranked reconnaissance phase: with fewer than five raw indents on hand, the surrogate had not yet been fitted, so targets came from the vision path instead, and both reconnaissance arrays fell on the carbon-rich matrix at its boundary with an Fe-rich phase. Rounds 3–5 formed the first Gaussian-process cluster, each site chosen within 20–27 µm of the last, all three on the same Zn-rich particle. In round 6, the surrogate sent the array to a corner of the search area that none of rounds 1–5 had sampled. The array landed on the carbon-rich matrix, and the measurement that came back was correspondingly low: hardness of 0.39 GPa and modulus of 7 GPa, well below every neighboring value (about a quarter of the round-5 hardness and less than a tenth of its modulus); only one of the array's four indents was valid. The measurement critic returned “more data needed” rather than accepting it, and, on the rule engine’s “continue” decision, the orchestrator briefed the next round rather than stopping. After refitting on that result, the surrogate relocated the round-7 array roughly 200 µm in the opposite direction, to a third region also unvisited by rounds 1–5: the interior of an Fe-rich (steel) particle. Expected improvement there recovered by roughly an order of magnitude (Supplementary Fig. S4). The array that came back was the best measurement of the entire campaign (hardness 4.28 ± 0.45 GPa and modulus 189 ± 12 GPa, with all four indents valid), and round 8 confirmed it with a comparable result nearby on the same particle. No person chose either the round-6 or the round-7 coordinate: both came from the surrogate, and the autonomous approval policy supplied the approval for execution. Read against the post-campaign EDS map (Supplementary Fig. S5) and the optical frames the agents captured during the campaign (Supplementary Fig. S6), the campaign’s path therefore ended on the Fe-rich phase (rounds 7–8). This phase returned the highest hardness and modulus of the campaign, consistent with the compiled objective, whose weighted score increases with hardness and modulus (Supplementary Fig. S7c). The large spread within the round-1 and round-2 arrays (Figure 5b,c) arose because these arrays sat at the boundary between the carbon-rich matrix and an Fe-rich phase, so some of their indents sampled the harder Fe-rich side.

The campaign also exercised the fault handling built into the system. In round 9, a kernel restart, used to test how the system handles a failure, interrupted the vendor result export; the backup panel read returned no valid indent, and the measurement critic reported the result as missing rather than substituting a plausible value. In round 10, the approved stage move timed out on the connection to the instrument computer, and the hardware-communication safety check stopped the campaign before any indent was placed. Both faults were detected, attributed to a specific layer and logged, and neither produced a substituted value or a repeated command (Figure 4). This is the behavior required before campaigns can be allowed to run unattended for longer.

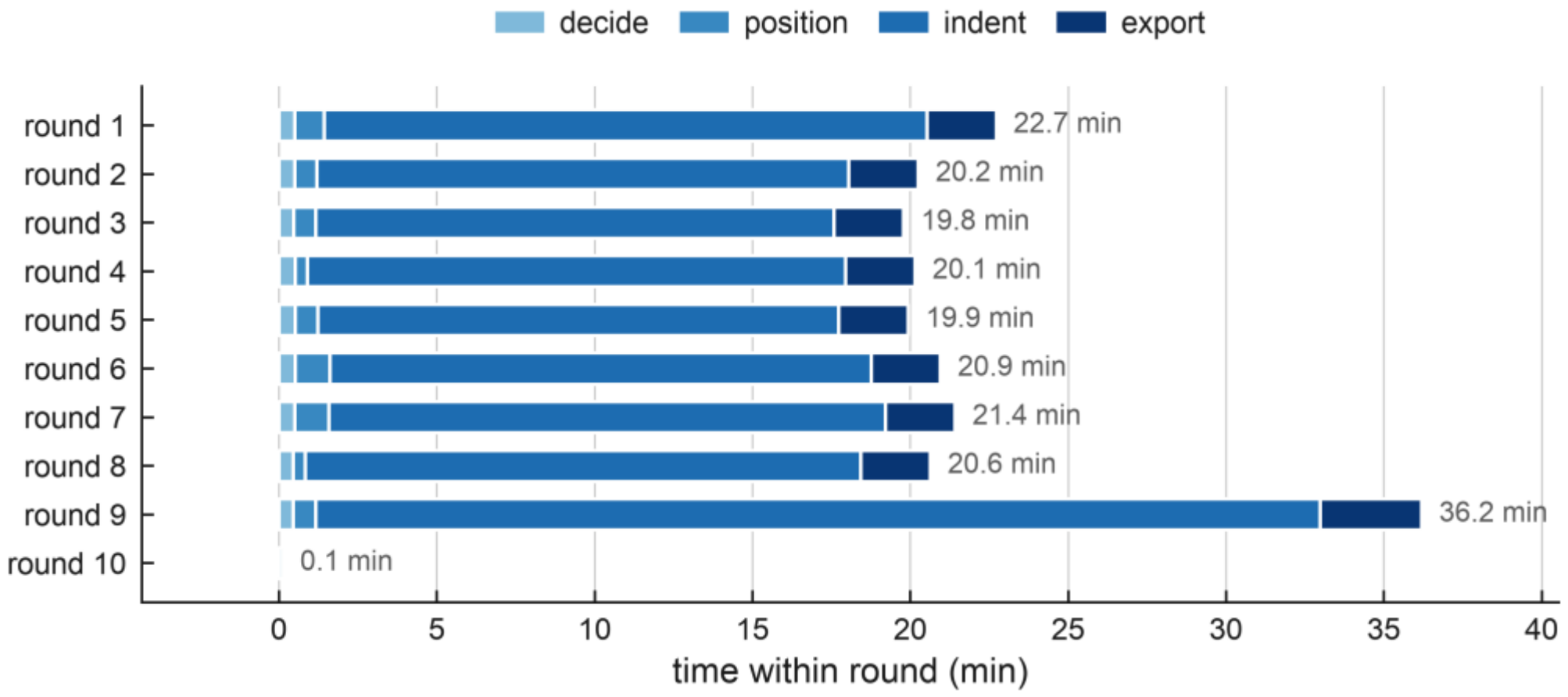

**Figure 4.** Wall-clock anatomy of each round of campaign 0818_162248, from the orchestrator's decision to the recorded result, with no per-round human approval for rounds 2–10; round 1 was the operator-approved reconnaissance round. Rounds 1–8 each took 19.8–22.7 minutes end to end; rounds 9 and 10 are described in Section 3.2.

## 3.3 Indent-level data and measurement procedure

Figure 5 shows the measured sites of the flagship campaign in visit order (Figure 5a), the hardness and modulus of each round with their reported uncertainty (Figure 5b,c), and the indent-level data behind them. Figure 5d–f show the raw load–displacement curves and the resulting hardness and modulus as a function of depth for every indent of rounds 1–8, showing the detail behind every array-averaged value quoted in this paper. Hardness and modulus vary with depth within a single indent, as is typical at these depth ranges[49,50], and the single value reported per array is the Oliver–Pharr result computed from each curve's unloading segment (Section 2.7). In rounds 7 and 8 the modulus decreases from about 210–220 GPa near the surface toward about 115 GPa at 1000 nm, consistent with a stiff Fe-rich particle supported by a more compliant matrix.

The hardness and modulus values in Figures 3–5 are vendor-exported Oliver–Pharr results[46,47], obtained with the same test method and analysis an operator would use. The agents decide where to indent; they do not modify the vendor’s analysis. The phase-resolved values are consistent with typical ranges for the identified phases (Fe-rich steel: hardness of about 2–6 GPa and modulus of about 200 GPa; zinc and its alloys: modulus of about 100 GPa; carbon-rich matrix: hardness below 0.5 GPa and modulus of a few GPa).

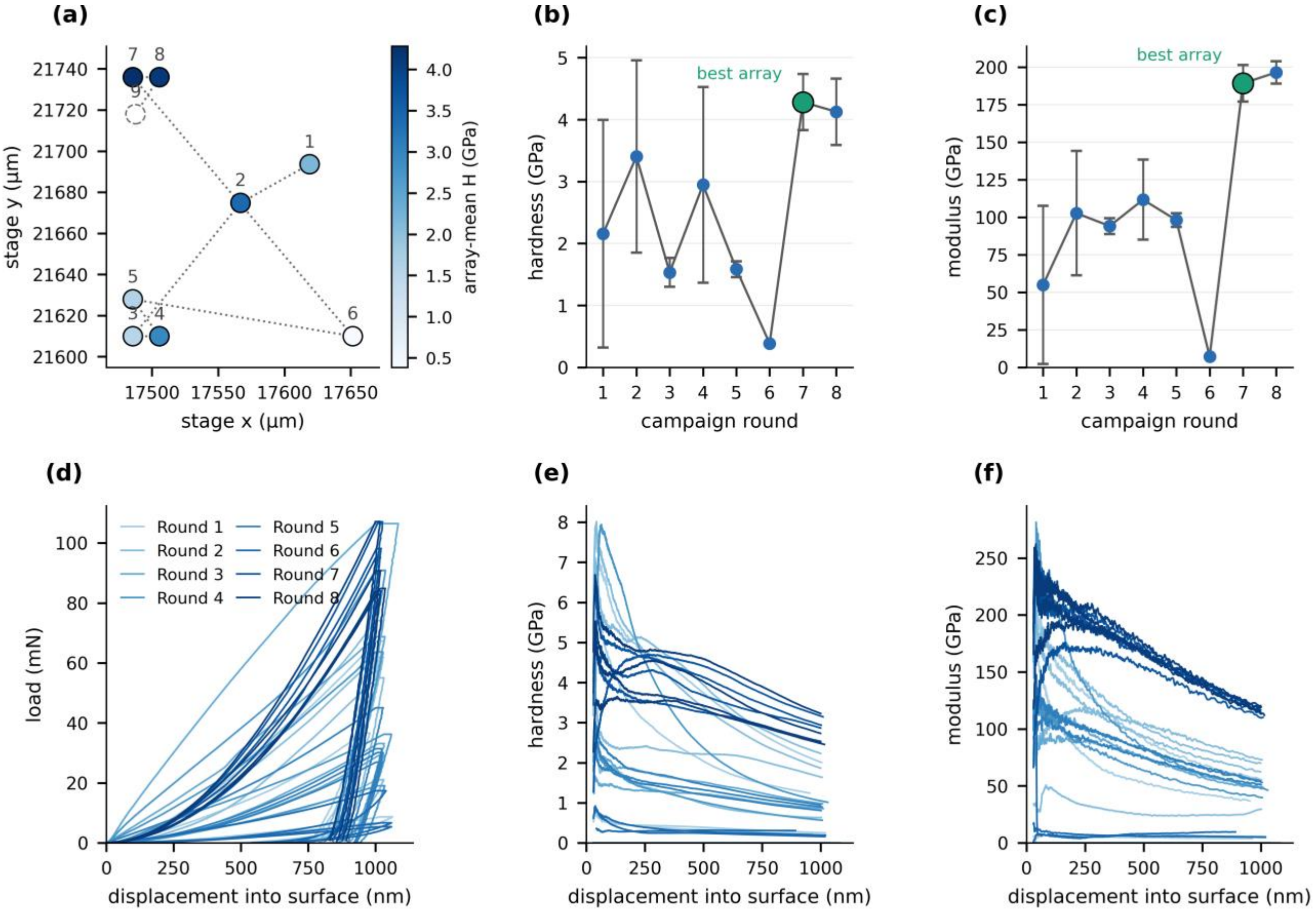

**Figure 5.** Measured sites and indent-level data for campaign 0818_162248. (a) Measured sites in stage coordinates (μm), labeled by round and colored by array-mean hardness, with the visit order traced. The open circle marks round 9, which returned no valid value. (b,c) Array-mean hardness and modulus at each round with their reported uncertainty (standard deviation of the valid indents); the round-7 best array is marked. (d) Load–displacement curves, (e) hardness and (f) modulus as a function of displacement into the surface for all indents of rounds 1–8 ($n = 32$, including indents that failed validation). All panels show hardware data from vendor-exported values.

### **3.4 A second specimen:** language-model site selection **on a graded thin-film library**

The eleventh campaign (1108_205721) applied the same architecture to the Ta–Ti–Hf–Zr thin-film library (Section 2.1) with two changes: the agent stack reached the same command layer over the laboratory network (Section 2.1), and a language-model site planner chose the sites inside an operator-approved 5 × 5 mm working area (Section 2.5). The operator asked in plain English for the library to be mapped and for the regions with the highest hardness and modulus to be found; the language model compiled this into equal weights on hardness and modulus, a 200-indent budget, ten rounds of one 2 × 2 array (15 μm spacing, 200 nm target depth), and acceptance criteria of at least 10% improvement over the survey baseline, four arrays and nine locations. After approving the objective, the hypothesis, the working area and round 1, the operator armed the autonomous approval policy, and rounds 2–10 ran without a person approving a round or choosing a coordinate.

In the coverage rounds the planner placed the first array at the center of the working area and the next four at its corners; in the discovery rounds it consulted the surrogate once (round 6, accepting its first-ranked site, 167 μm from the round-5 array) and then placed arrays at the high-y edge (round 7) and along the low-x edge (rounds 8–10) of the working area (Figure 3a,b). All 40 indents returned valid vendor-exported values. Array-mean hardness ranged from 2.38 to 3.37 GPa and modulus from 58.5 to 90.2 GPa (Figure 3c,d). The best array was round 6, at 3.37 ± 1.03 GPa and 90.2 ± 18.2 GPa (mean ± sample standard deviation of four indents), 20.5% above the survey baseline on the weighted score, so all acceptance criteria were met. The rule engine ended the campaign at its ten-round limit, with 160 of the 200 indents unused. Load–displacement curves, depth profiles, the final surrogate posterior, the round durations and the planner’s decision log are given in Supplementary Figs. S8–S11 and Supplementary Table S2.

Two features of this campaign define what the result can demonstrate. First, the working area spans about 5% of the wafer diameter, so the composition changes by only a few atomic percent across it. Second, the arrays at or next to the corners of the working area (rounds 2–6) show the largest within-array scatter (coefficient of variation of hardness 16–47%, against 8–10% for rounds 1 and 7–10), and in hardness the best array lies within one standard deviation of rounds 7–10. Within this scope, the campaign demonstrates the architecture running a complete, objective-driven campaign on a second specimen; identifying a composition with superior properties was not an objective of this campaign and remains a direction for future work.

## 4. Discussion

This section discusses, in turn, why panel readback serves only as a monitoring channel (Section 4.1), which layer made each decision and what the language model contributed (Section 4.2), what the simulated campaigns add (Section 4.3), what the hardware results demonstrate and their current limits (Section 4.4), and how the approach can be extended and transferred to other instruments (Section 4.5).

### 4.1 Panel readback as a monitoring rather than a reporting channel

Panel readback by optical character recognition is attractive for any user-interface-driven instrument precisely because it is the one channel guaranteed to exist: whatever the application displays can be read. That same generality is why we built it as a backup rather than a primary data path: the panel reports a quantity whose definition may not be the one the experimenter believes they are recording, so a plausible-looking number from that channel could pass downstream validation unchallenged. A system of this kind should treat panel readback as a monitoring and interlock channel and reserve any reported material property for the vendor's own exported analysis, validated against a reference material.

### 4.2 Control provenance: which layer actually decided

Figure 6 reports control provenance for the eighteen campaigns run on the rebuilt architecture. These comprise every campaign with decision-level provenance records, including the seven rebuilt-architecture hardware campaigns of Table 1. Of the 92 orchestrator decisions logged across these campaigns, the rule engine's own procedure was authoritative throughout: the language-model advisor concurred with the rule engine on 72 decisions and never exercised the override that the architecture permits. On a further 16 decisions, its advisory output was unusable (malformed, incomplete or otherwise invalid), and the rule engine proceeded on its own. A further 4 decisions were hard stops that are never delegated to the model in the first place, leaving 88 decisions on which the model was actually consulted. Objective compilation is where the language model was used most: 17 of these 18 campaigns had their objective compiled by the language model rather than the deterministic fallback parser.

The language model's role in the flagship campaign extends beyond the continue, escalate and stop advisory counted in Figure 6 (Table 3). It compiled the operator's sentence into the specification that scored every candidate site: equal weights on hardness and modulus, a 100-indent budget, and acceptance criteria of at least 10% improvement over the survey baseline, three arrays and nine locations. As the image-analysis agent, the vision-language model read each live optical frame, identified phase regions, boundaries, pores, scratches and inclusions, and proposed candidate indentation sites with an estimate of their usable area; candidates classified as pores or defects receive the lowest priority in the objective ranking, and every proposal is checked against the imaged feature footprint before it can execute (Section 2.4). In the flagship campaign the round-2 site was one of the vision-language model's proposals and returned the highest array-mean hardness of the reconnaissance phase (3.40 GPa, with two indents near 5 GPa), while the round-1 site came from the classical segmentation path that cross-checks it. From round 3 onward the Gaussian-process surrogate selected the sites, and the image-analysis agent continued to analyze each new frame. The literature and hypothesis roles supplied context and a testable prediction (Supplementary Table S1).

**Table 3**. Roles of the language model in the flagship campaign (0818_162248), taken from the campaign journal.

| Role | Output | Effect on the campaign |
| --- | --- | --- |
| Objective compilation | Weighted goals (hardness and modulus, equal weights), budget and acceptance criteria compiled from the operator's sentence | Defined the score used to rank image targets and surrogate proposals, and the criteria evaluated by the rule engine |
| Image analysis (vision-language model, cross-checked by classical segmentation) | Phase regions, boundaries, pores, scratches and inclusions; candidate sites with usable-area estimates | Supplied the round-1 and round-2 sites (round 2 from the vision-language model); pore and defect candidates ranked lowest |
| Literature and hypothesis | 20 retrieved sources; a testable hypothesis signed off at Gate 1 | Context and an auditable prediction; no site selection |
| Decision advisor | A comment on each continue, escalate or stop decision | Concurred with the rule engine on every decision; no override |

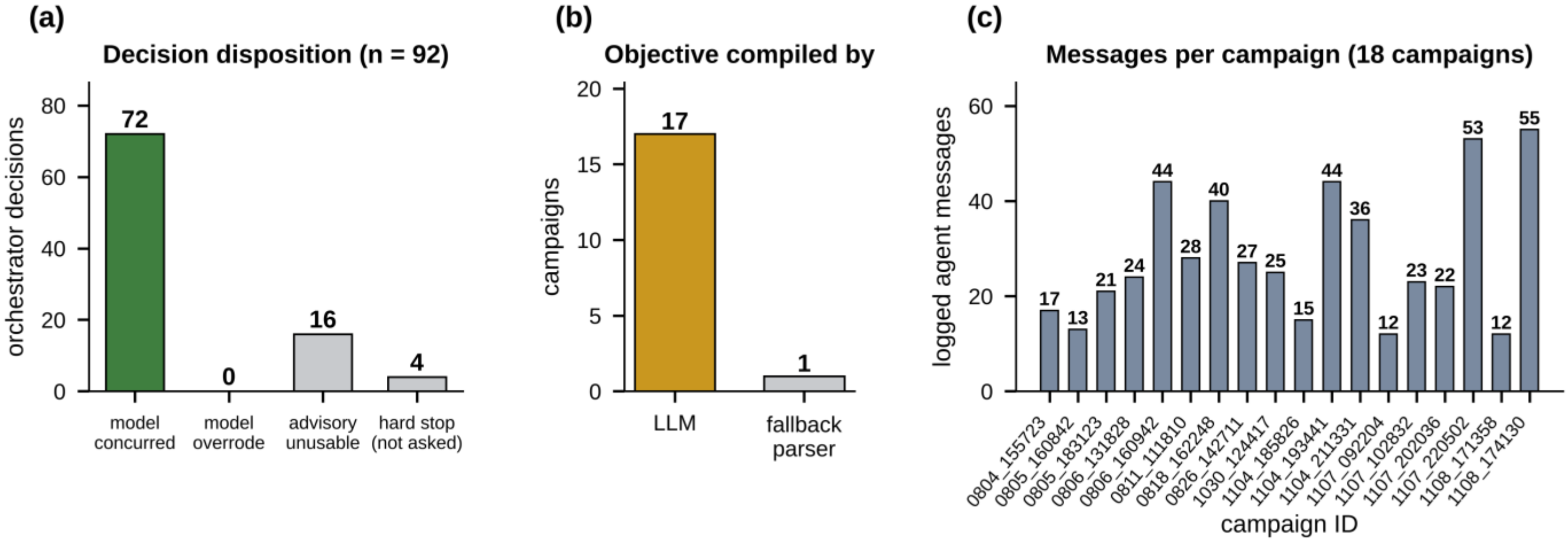

**Figure 6.** Control provenance across the eighteen rebuilt-architecture campaigns (all campaigns with decision-level provenance records; Section 4.2). (a) Disposition of all 92 orchestrator decisions: 72 where the model's advisory concurred with the rule engine, 0 overrides, 16 where the model's advisory was unusable and the rule engine proceeded

alone, and 4 hard stops never put to the model. (b) Objective compilation used the language model in 17 of 18 campaigns. (c) Logged inter-agent messages per campaign. Concurrence indicates agreement with the rule engine’s decision; it is not an independent measure of the quality or usefulness of the model’s advice. The thin-film campaign (Section 3.4) is reported separately and not included.

The thin-film campaign extends the language model’s role to choosing sites, so its provenance is reported separately and is not pooled with the counts above (Supplementary Table S2). The planner placed the site itself in nine rounds and consulted the surrogate in one; in the five coverage rounds its own choices coincided with the first-ranked point of the surrogate’s coverage advice. The best array came from round 6, the only round in which it consulted the surrogate and accepted its first-ranked site. In rounds 7–10 it chose sites itself, each 1.6–2.3 mm from the best array, while citing proximity to the highest-modulus region as its reason; none of those rounds surpassed round 6. The working area, the spacing rule and the round limit bounded what these choices could cost, and decision-level logging kept the relationship between stated reasoning and chosen coordinate fully visible. We read this as support for keeping language-model site selection inside a validated envelope with full provenance, not as evidence that it improves on the surrogate.

The same pattern held in the sixteen earlier campaigns that predate the rebuilt architecture: all 21 orchestrator decisions were issued by the rule engine, the model was consulted but never overrode it, and the model compiled the objective in 8 of the 10 orchestrator-driven campaigns. Across every campaign we have logged, the language model has not produced a decision advisory that changed the rule engine's continue, escalate or stop decision. This is the behavior the architecture was designed to produce: the decisions reserved to the rule engine (continue, escalate, stop) are cheap to specify correctly and expensive to get wrong on an instrument where every action destroys material. This pattern held during the autonomous campaign exactly as it did under per-round approval. The task we handed the language model (turning a sentence a materials scientist would actually say into weighted goals, a budget and checkable acceptance thresholds) is the one that is hard to specify by rule, and it is the task the model performed in 25 of 28 orchestrator campaigns. We have not, however, evaluated these compilations against a reference specification or compared them with a deterministic form or template, so the present data establish that the language model served as a natural-language interface to the specification, not that it improved experimental outcomes. Post-campaign EDS mapping does show that the objective the model compiled was carried through to the instrument: the surrogate, optimizing the compiled weights, moved the indenter onto the Fe-rich phase that gave the campaign’s highest hardness and modulus (Section 3.2). Because the rule engine was given precedence by construction, this describes how the architecture behaved rather than how a language model would act with more authority. The autonomy demonstrated here is autonomy of execution, with bounded authority over local measurement-plan variables, rather than unbounded authority over campaign-level safety decisions, a distinction that is easily blurred in systems of this class[51]. “LLM-compiled, rule-governed, autonomously executed” describes the resulting division of labor, in which the language model compiles intent and a rule engine governs execution; “LLM-driven autonomous laboratory” does not. Given the safety infrastructure available today, we consider the former the appropriate design for a system of this kind. As verification and monitoring tooling for language-model outputs matures, that judgment, not the underlying safety requirement, is what should be revisited.

## 4.3 Simulated campaigns and the exploratory language-model comparison

Thirteen further campaigns ran the identical agent stack against the in-process simulator, where the loop is not rate-limited by a physical instrument. There, campaigns do reach their acceptance criteria: using the same running within-campaign statistic, best-array scores across the seven objective-driven simulated campaigns span 21.9–29.1% against a 10% requirement (the best array must exceed the running within-campaign mean of the weighted objective score by at least 10%). Three ended “objective met”, two “budget exhausted”, and two were stopped mid-campaign by the operator. The one independent check available anywhere in this work is the simulator's hidden ground-truth map: in the two fully executed simulated campaigns, the site the orchestrator identified as best fell on the simulated hard precipitate phase in both cases, with measured hardness matching ground truth to within a few percent. That confirms that the targeting logic concentrates measurement where the objective asked it to. Measurement fidelity is a separate question that this simulated check cannot address, because the simulated measurement is the ground truth by construction; the hardware campaigns above address it instead.

## 4.4 What this work demonstrates and its current limits

After a human setup (the objective, the hypothesis sign-off, and one observed round), rounds 2–10 ran over approximately three hours within a human-approved objective and budget, with no person approving a round or choosing a coordinate; array size, spacing, target depth and target load were not agent-selected (Section 3.1). The system therefore demonstrates campaign-level autonomy within a constrained action envelope on one instrument.

Four points are not yet established by this work: (i) that surrogate-guided site selection is more efficient than grid, random, space-filling or expert selection, because no matched baseline was run; (ii) that the language model improves experimental outcomes, because its compilations were not evaluated against a reference; (iii) generalization beyond the two specimens and objectives tested here, or to other instruments; and (iv) laboratory-level autonomy.

The two-phase structure behind that result is central to the contribution. For an autonomous instrument system, the main risk is that a wrong decision on an irreversible action cannot be undone; within the logged campaigns, the rule-governed decision layer behaved as designed. The architecture reported here addresses this risk by making the decision to permit unattended, irreversible action itself a single, explicit, auditable human act (Section 2.4). After that act, the agents are given authority over the local measurement plan and over execution of the physical indent, inside an operator-defined envelope (Section 2.1), until the pre-approved budget or objective is reached or something goes wrong. We consider this a more credible route to unsupervised operation than either extreme: full, unbounded delegation to a language model, which offers no architectural reason to trust that a wrong decision will not reach the instrument, or a purely scripted plan, which cannot use what a campaign has already learned. On this evidence, the path to a system that needs no acknowledgement at all is not to remove the remaining gate but to widen the pre-approved envelope (more specimens, more objective types, and more failure modes from which the system recovers rather than stops), while keeping the provenance of every decision as legible as it is today.

## 4.5 Scope and outlook

The results above concern autonomous execution; the next steps concern the measurements and their comparative value. On the measurement side, the hardness and modulus values reported here are vendor-exported Oliver–Pharr results; a reference-material check, thermal-drift correction, and standard shallow-depth corrections remain to be completed[49,50,52–54]. These are standard requirements for any nanoindentation study, whether operated by a person or by an agent, and are independent of the automation itself. On the comparative side, the agent’s site selection has not yet been benchmarked against grid, random or expert placement. Prior work on the same class of instrument reported roughly thirty-fold improvement over grid mapping under a calibrated cost model[26], and established benchmarking practice for Bayesian optimization[55] provides a protocol for the same comparison here. The surrogate is a smooth, stationary Gaussian process (Section 2.5), a form suited to properties that vary gradually with position rather than to sharp phase boundaries. On this particulate specimen it nonetheless captured the first-order trend of the operator-defined objective score within the search window, directing the round-7 proposal toward the region where the highest hardness and modulus were measured. Compositionally graded libraries, such as sputtered thin films, are a closer match to this smoothness assumption; for particulate or otherwise heterogeneous specimens, natural extensions include defining length scales in physical units and supplying the image agent’s phase labels as additional surrogate inputs. The thin-film campaign (Section 3.4) is a first step in this direction, with a 5 × 5 mm working area spanning a few atomic percent of composition across the library. The present evidence comes from eleven hardware campaigns, two of them run autonomously beyond round 1, on two specimens with one operator and one instrument. The natural next steps are a matched hardware comparison against grid and expert baselines with reference-material validation, longer unattended runs beyond this first operator-monitored trial, and extension of the pre-approved envelope to further specimens, objectives and recoverable failure modes. Post-campaign characterization maps such as the EDS map, used here only to validate the agents' discoveries and never shown to them, could in future be supplied to the agents as an additional input for site selection. Because the agents act on the instrument only through its operator interface and an allow-listed command layer, the same architecture could be transferred to other characterization instruments that lack a programmatic interface, with the instrument-specific commands and safety checks redefined for each.

## 5. Conclusion

Mechanical characterization has long been a step in materials discovery that requires an operator at the instrument. This work shows that this step can be carried out autonomously within an operator-approved envelope. A team of AI agents drove a commercial nanoindenter through an allow-listed command layer that operates the same screen, keyboard and mouse controls an operator uses, without a vendor programming interface. The agents closed the full experimental loop in all eleven hardware campaigns. In the flagship campaign, a single human authorization was enough for the agents to carry the experiment through rounds 2–10 over about three hours: they imaged the surface, chose where to indent, measured, and decided what to do next, without a person selecting a single site. Guided by the objective compiled from the operator’s plain-English request, they started on the carbon-rich matrix, worked across a Zn-rich particle, briefly probed the soft matrix again, and then relocated about 200 µm to an Fe-rich steel particle, the hardest and stiffest phase the campaign measured. Post-campaign elemental mapping, which the agents never saw, confirmed where they had arrived. A second campaign, on a graded Ta–Ti–Hf–Zr thin-film library, showed the same envelope holding when the language model also chose where to indent.

The result rests on a simple division of labor. The language model translates human intent into machine-checkable goals, a Gaussian-process surrogate proposes where to look next, and a deterministic rule engine, which the language model never overrode in 113 logged decisions, decides whether the campaign continues. This separation provides a practical basis for delegating irreversible physical actions to software within an operator-approved envelope, and it requires no programming interface from the instrument maker. These campaigns are a first step. The next is to test the system over longer campaigns, running for many hours to days and continuing until it reaches its budget or objective, on a wider range of specimens. Beyond that lies the direction this architecture is built for: fully autonomous exploration of compositionally complex materials such as multi-element alloys and combinatorial thin-film libraries, where the agents would not only pursue an objective set by the operator but help define the objective itself, deciding which properties and regions of composition space are worth measuring next.

## Author contributions

**Munireach Nannory:** Conceptualization, Methodology, Investigation, Formal analysis, Data curation, Writing – original draft, Writing – review & editing. **Stephen Puplampu:** Conceptualization, Methodology, Investigation, Writing – review & editing. **Sheryl Sanchez:** Conceptualization, Methodology, Investigation, Writing – review & editing. **Oliver Winkler:** Investigation. **Vivek Chawla:** Methodology, Investigation, Writing – review & editing. **Sergei Kalinin:** Conceptualization, Resources, Supervision, Writing – review & editing, Funding acquisition. **Mahshid Ahmadi:** Conceptualization, Resources, Supervision, Writing – review & editing, Funding acquisition. **Dayakar Penumadu:** Conceptualization, Resources, Supervision, Project administration, Writing – review & editing, Funding acquisition.

## Conflicts of interest

There are no conflicts to declare.

## Data availability

The agent-stack source code, including the model configuration and role prompts, is available at https://github.com/munireachnannory/llm-agents-nanoindentation. Language-model inference used the open-weight models Qwen2.5-72B-Instruct and Qwen2.5-VL-72B-Instruct through the Hugging Face Inference API; the language-model input and output logs for each campaign are included in the data deposit.

## Acknowledgment

This research was primarily supported by the National Science Foundation Programmable Cloud Laboratories (PCL) Test Bed program through ATHENA: Advanced Testbed for High-throughput Experimentation in Nano- and Atomic Science (Award No. 2607469). Additional support was provided by the National Science Foundation Materials Research Science and Engineering Center program through the UT Knoxville Center for Advanced Materials and Manufacturing (DMR-2309083). We thank Prof. Timothy J. Truster (University of Tennessee, Knoxville) for his editorial input on the overall structure of this paper. During the preparation of this manuscript, the authors used Claude (Anthropic) to improve the language, grammar and readability of the text; the authors reviewed and edited the content and take full responsibility for the publication.

# References

1 R. D. King, J. Rowland, S. G. Oliver, M. Young, W. Aubrey, E. Byrne, M. Liakata, M. Markham, P. Pir, L. N. Soldatova, A. Sparkes, K. E. Whelan and A. Clare, The Automation of Science, *Science*, 2009, **324**, 85–89.

2 P. Nikolaev, D. Hooper, F. Webber, R. Rao, K. Decker, M. Krein, J. Poleski, R. Barto and B. Maruyama, Autonomy in materials research: a case study in carbon nanotube growth, *npj Comput. Mater.*, 2016, **2**, 16031.

3 B. P. MacLeod, F. G. L. Parlane, T. D. Morrissey, F. Häse, L. M. Roch, K. E. Dettelbach, R. Moreira, L. P. E. Yunker, M. B. Rooney, J. R. Deeth, V. Lai, G. J. Ng, H. Situ, R. H. Zhang, M. S. Elliott, T. H. Haley, D. J. Dvorak, A. Aspuru-Guzik, J. E. Hein and C. P. Berlinguette, Self-driving laboratory for accelerated discovery of thin-film materials, *Sci. Adv.*, 2020, **6**, eaaz8867.

4 B. Burger, P. M. Maffettone, V. V. Gusev, C. M. Aitchison, Y. Bai, X. Wang, X. Li, B. M. Alston, B. Li, R. Clowes, N. Rankin, B. Harris, R. S. Sprick and A. I. Cooper, A mobile robotic chemist, *Nature*, 2020, **583**, 237–241.

5 N. J. Szymanski, B. Rendy, Y. Fei, R. E. Kumar, T. He, D. Milsted, M. J. McDermott, M. Gallant, E. D. Cubuk, A. Merchant, H. Kim, A. Jain, C. J. Bartel, K. Persson, Y. Zeng and G. Ceder, An autonomous laboratory for the accelerated synthesis of inorganic materials, *Nature*, 2023, **624**, 86–91.

6 E. Stach, B. DeCost, A. G. Kusne, J. Hattrick-Simpers, K. A. Brown, K. G. Reyes, J. Schrier, S. Billinge, T. Buonassisi, I. Foster, C. P. Gomes, J. M. Gregoire, A. Mehta, J. Montoya, E. Olivetti, C. Park, E. Rotenberg, S. K. Saikin, S. Smullin, V. Stanev and B. Maruyama, Autonomous experimentation systems for materials development: a community perspective, *Matter*, 2021, **4**, 2702–2726.

7 M. Abolhasani and E. Kumacheva, The rise of self-driving labs in chemical and materials sciences, *Nat. Synth.*, 2023, **2**, 483–492.

8 G. Tom, S. P. Schmid, S. G. Baird, Y. Cao, K. Darvish, H. Hao, S. Lo, S. Pablo-García, E. M. Rajaonson, M. Skreta, N. Yoshikawa, S. Corapi, G. D. Akkoc, F. Strieth-Kalthoff, M. Seifrid and A. Aspuru-Guzik, Self-driving laboratories for chemistry and materials science, *Chem. Rev.*, 2024, **124**, 9633–9732.

9 A. E. Gongora, B. Xu, W. Perry, C. Okoye, P. Riley, K. G. Reyes, E. F. Morgan and K. A. Brown, A Bayesian experimental autonomous researcher for mechanical design, *Sci. Adv.*, 2020, **6**, eaaz1708.

10 C. A. Schuh, Nanoindentation studies of materials, *Mater. Today*, 2006, **9**, 32–40.

11 L. Lu, M. Dao, P. Kumar, U. Ramamurty, G. E. Karniadakis and S. Suresh, Extraction of mechanical properties of materials through deep learning from instrumented indentation, *Proc. Natl. Acad. Sci. U. S. A.*, 2020, **117**, 7052–7062.

12 M. Nannory, V. Chawla, C. O’Neil, D. Penumadu and T. J. Truster, Rapid mechanical property identification from shallow nanoindentation using actual tip geometry and machine learning, *J. Mater. Res. Technol.*, 2026, **45**, 5912–5927.

13 V. Chawla, S. B. Puplampu, M. Nannory, C. Kirk, S. Kalinin, D. Penumadu and T. J. Truster, Towards plastic property extraction from shallow indentation data, *Mater. Des.*, 2026, **271**, 117138.

14 X.-D. Xiang, X. Sun, G. Briceño, Y. Lou, K.-A. Wang, H. Chang, W. G. Wallace-Freedman, S.-W. Chen and P. G. Schultz, A combinatorial approach to materials discovery, *Science*, 1995, **268**, 1738–1740.

15 M. L. Green, I. Takeuchi and J. R. Hattrick-Simpers, Applications of high throughput (combinatorial) methodologies to electronic, magnetic, optical, and energy-related materials, *J. Appl. Phys.*, 2013, **113**, 231101.

16 A. Ludwig, Discovery of new materials using combinatorial synthesis and high-throughput characterization of thin-film materials libraries combined with computational methods, *npj Comput. Mater.*, 2019, **5**, 70.

17 G. Constantinides, K. S. Ravi Chandran, F.-J. Ulm and K. J. Van Vliet, Grid indentation analysis of composite microstructure and mechanics: principles and validation, *Mater. Sci. Eng., A*, 2006, **430**, 189–202.

18 N. X. Randall, M. Vandamme and F.-J. Ulm, Nanoindentation analysis as a two-dimensional tool for mapping the mechanical properties of complex surfaces, *J. Mater. Res.*, 2009, **24**, 679–690.

19 H. Besharatloo and J. M. Wheeler, Influence of indentation size and spacing on statistical phase analysis via high-speed nanoindentation mapping of metal alloys, *J. Mater. Res.*, 2021, **36**, 2198–2212.

20 E. D. Hintsala, U. Hangen and D. D. Stauffer, High-throughput nanoindentation for statistical and spatial property determination, *JOM*, 2018, **70**, 494–503.

21 A. Bohn, A. Alwen and A. M. Hodge, Nanoindentation criteria for combinatorial thin film libraries, *Adv. Eng. Mater.*, 2026, **28**, e202502562.

22 V. Chawla, D. Penumadu and S. Kalinin, Automation of nanoindentation targeting control using machine vision, *Rev. Sci. Instrum.*, 2026, **97**, 043901.

23 V. Chawla, D. Penumadu and S. Kalinin, Automating nanoindentation: optimizing workflows for precision and accuracy, *arXiv*, 2025, preprint, arXiv:2504.18525v1, https://arxiv.org/abs/2504.18525v1.

24 W. M. P. van der Aalst, M. Bichler and A. Heinzl, Robotic process automation, *Bus. Inf. Syst. Eng.*, 2018, **60**, 269–272.

25 R. Syed, S. Suriadi, M. Adams, W. Bandara, S. J. J. Leemans, C. Ouyang, A. H. M. ter Hofstede, I. van de Weerd, M. T. Wynn and H. A. Reijers, Robotic process automation: contemporary themes and challenges, *Comput. Ind.*, 2020, **115**, 103162.

26 V. Chawla, S. Puplampu, H. Zhu, P. D. Rack, D. Penumadu and S. Kalinin, Accelerated materials discovery through cost-aware Bayesian optimization of real-world indentation workflows, *arXiv*, 2025, preprint, arXiv:2511.16930v1, https://arxiv.org/abs/2511.16930v1.

27 R. Emery, S. B. Puplampu, A. Wood, D. Penumadu, E. A. Lass, J. Lasseter, K. A. Unocic, S. Chen, Y. Zhao, S. J. Zinkle, T. Liang, H. Xu, D. A. Gilbert, C. C. Buchanan, P. K. Liaw and P. D. Rack, Thin film combinatorial sputtering of TaTiHfZr refractory compositionally complex alloys for rapid materials discovery, *Mater. Des.*, 2025, **250**, 113643.

28 V. Chawla, D. Penumadu and S. Kalinin, Random combinatorial libraries and automated nanoindentation for high-throughput structural materials discovery, *arXiv*, 2025, preprint, arXiv:2512.12164v1, https://arxiv.org/abs/2512.12164v1.

29 M. C. Ramos, C. J. Collison and A. D. White, A review of large language models and autonomous agents in chemistry, *Chem. Sci.*, 2025, **16**, 2514–2572.

30 D. A. Boiko, R. MacKnight, B. Kline and G. Gomes, Autonomous chemical research with large language models, *Nature*, 2023, **624**, 570–578.

31 A. M. Bran, S. Cox, O. Schilter, C. Baldassari, A. D. White and P. Schwaller, Augmenting large language models with chemistry tools, *Nat. Mach. Intell.*, 2024, **6**, 525–535.

32 S. Yao, J. Zhao, D. Yu, N. Du, I. Shafran, K. Narasimhan and Y. Cao, ReAct: synergizing reasoning and acting in language models, in *Proceedings of the International Conference on Learning Representations (ICLR)*, 2023, https://arxiv.org/abs/2210.03629v3.

33 K. M. Jablonka, Q. Ai, A. Al-Feghali, S. Badhwar, J. D. Bocarsly, A. M. Bran, S. Bringuier, L. C. Brinson, K. Choudhary, D. Circi, S. Cox, W. A. de Jong, M. L. Evans, N. Gastellu, J. Genzling, M. V. Gil, A. K. Gupta, Z. Hong,

A. Imran, S. Kruschwitz, A. Labarre, J. Lála, T. Liu, S. Ma, S. Majumdar, G. W. Merz, N. Moitessier, E. Moubarak, B. Mouriño, B. Pelkie, M. Pieler, M. C. Ramos, B. Ranković, S. G. Rodriques, J. N. Sanders, P. Schwaller, M. Schwarting, J. Shi, B. Smit, B. E. Smith, J. Van Herck, C. Völker, L. Ward, S. Warren, B. Weiser, S. Zhang, X. Zhang, G. A. Zia, A. Scourtas, K. J. Schmidt, I. Foster, A. D. White and B. Blaiszik, 14 examples of how LLMs can transform materials science and chemistry: a reflection on a large language model hackathon, *Digital Discovery*, 2023, **2**, 1233–1250.

34 M. Ziatdinov, Y. Liu, K. Kelley, R. Vasudevan and S. V. Kalinin, Bayesian active learning for scanning probe microscopy: from Gaussian processes to hypothesis learning, *ACS Nano*, 2022, **16**, 13492–13512.

35 Y. Liu, M. A. Ziatdinov, R. K. Vasudevan and S. V. Kalinin, Explainability and human intervention in autonomous scanning probe microscopy, *Patterns*, 2023, **4**, 100858.

36 S. V. Kalinin, M. Ziatdinov, J. Hinkle, S. Jesse, A. Ghosh, K. P. Kelley, A. R. Lupini, B. G. Sumpter and R. K. Vasudevan, Automated and autonomous experiments in electron and scanning probe microscopy, *ACS Nano*, 2021, **15**, 12604–12627.

37 I. Mandal, J. Soni, M. Zaki, M. M. Smedskjaer, K. Wondraczek, L. Wondraczek, N. N. Gosvami and N. M. A. Krishnan, Evaluating large language model agents for automation of atomic force microscopy, *Nat. Commun.*, 2025, **16**, 9104.

38 P. Sudharshan Phani and W. C. Oliver, A critical assessment of the effect of indentation spacing on the measurement of hardness and modulus using instrumented indentation testing, *Mater. Des.*, 2019, **164**, 107563.

39 Qwen, A. Yang, B. Yang, B. Zhang, B. Hui, B. Zheng, B. Yu, C. Li, D. Liu, F. Huang, H. Wei, H. Lin, J. Yang, J. Tu, J. Zhang, J. Yang, J. Yang, J. Zhou, J. Lin, K. Dang, K. Lu, K. Bao, K. Yang, L. Yu, M. Li, M. Xue, P. Zhang, Q. Zhu, R. Men, R. Lin, T. Li, T. Tang, T. Xia, X. Ren, X. Ren, Y. Fan, Y. Su, Y. Zhang, Y. Wan, Y. Liu, Z. Cui, Z. Zhang and Z. Qiu, Qwen2.5 technical report, arXiv, 2024, preprint, arXiv:2412.15115v2, https://arxiv.org/abs/2412.15115v2.

40 S. Bai, K. Chen, X. Liu, J. Wang, W. Ge, S. Song, K. Dang, P. Wang, S. Wang, J. Tang, H. Zhong, Y. Zhu, M. Yang, Z. Li, J. Wan, P. Wang, W. Ding, Z. Fu, Y. Xu, J. Ye, X. Zhang, T. Xie, Z. Cheng, H. Zhang, Z. Yang, H. Xu and J. Lin, Qwen2.5-VL technical report, arXiv, 2025, preprint, arXiv:2502.13923v1, https://arxiv.org/abs/2502.13923v1.

41 C. E. Rasmussen and C. K. I. Williams, *Gaussian Processes for Machine Learning*, MIT Press, Cambridge, MA, 2006.

42 F. Pedregosa, G. Varoquaux, A. Gramfort, V. Michel, B. Thirion, O. Grisel, M. Blondel, P. Prettenhofer, R. Weiss, V. Dubourg, J. Vanderplas, A. Passos, D. Cournapeau, M. Brucher, M. Perrot and É. Duchesnay, Scikit-learn: machine learning in Python, *J. Mach. Learn. Res.*, 2011, **12**, 2825–2830.

43 D. R. Jones, M. Schonlau and W. J. Welch, Efficient global optimization of expensive black-box functions, *J. Global Optim.*, 1998, **13**, 455–492.

44 B. Shahriari, K. Swersky, Z. Wang, R. P. Adams and N. de Freitas, Taking the human out of the loop: a review of Bayesian optimization, *Proc. IEEE*, 2016, **104**, 148–175.

45 T. Lookman, P. V. Balachandran, D. Xue and R. Yuan, Active learning in materials science with emphasis on adaptive sampling using uncertainties for targeted design, *npj Comput. Mater.*, 2019, **5**, 21.

46 W. C. Oliver and G. M. Pharr, An improved technique for determining hardness and elastic modulus using load and displacement sensing indentation experiments, *J. Mater. Res.*, 1992, **7**, 1564–1583.

47 W. C. Oliver and G. M. Pharr, Measurement of hardness and elastic modulus by instrumented indentation: advances in understanding and refinements to methodology, *J. Mater. Res.*, 2004, **19**, 3–20.

48 A. C. Fischer-Cripps, Critical review of analysis and interpretation of nanoindentation test data, *Surf. Coat. Technol.*, 2006, **200**, 4153–4165.

49 G. M. Pharr, E. G. Herbert and Y. Gao, The indentation size effect: a critical examination of experimental observations and mechanistic interpretations, *Annu. Rev. Mater. Res.*, 2010, **40**, 271–292.

50 W. D. Nix and H. Gao, Indentation size effects in crystalline materials: a law for strain gradient plasticity, *J. Mech. Phys. Solids*, 1998, **46**, 411–425.

51 J. Leeman, Y. Liu, J. Stiles, S. B. Lee, P. Bhatt, L. M. Schoop and R. G. Palgrave, Challenges in high-throughput inorganic materials prediction and autonomous synthesis, *PRX Energy*, 2024, **3**, 011002.

52 ISO 14577-1:2015, *Metallic materials – Instrumented indentation test for hardness and materials parameters – Part 1: Test method*, International Organization for Standardization, Geneva, 2015.

53 A. Bolshakov and G. M. Pharr, Influences of pileup on the measurement of mechanical properties by load and depth sensing indentation techniques, *J. Mater. Res.*, 1998, **13**, 1049–1058.

54 G. Feng and A. H. W. Ngan, Effects of creep and thermal drift on modulus measurement using depth-sensing indentation, *J. Mater. Res.*, 2002, **17**, 660–668.

55 Q. Liang, A. E. Gongora, Z. Ren, A. Tiihonen, Z. Liu, S. Sun, J. R. Deneault, D. Bash, F. Mekki-Berrada, S. A. Khan, K. Hippalgaonkar, B. Maruyama, K. A. Brown, J. Fisher III and T. Buonassisi, Benchmarking the performance of Bayesian optimization across multiple experimental materials science domains, *npj Comput. Mater.*, 2021, **7**, 188.

# Supplementary Information

# Governed Autonomous Nanoindentation on a Commercial Instrument with Large Language Model Agents

*Munireach Nannory,* Stephen Puplampu, Sheryl Sanchez, Oliver Winkler, Vivek Chawla*[a]*, Sergei Kalinin, Mahshid Ahmadi, and Dayakar Penumadu*

*Department of Civil and Environmental Engineering and Department of Materials Science and Engineering, University of Tennessee, Knoxville, TN 37996, USA*

[a]*Sandia National Laboratories, Albuquerque, NM 87185, USA*

*Corresponding author: nmunirea@vols.utk.edu

This document collects eleven supplementary figures that illustrate the autonomous nanoindentation loop: the round-1 autonomous targeting workflow (Figure S1), the objective-ranked targets proposed in round 7 of a campaign (Figure S2), the evolution of the Bayesian-optimization posterior across representative campaigns (Figure S3), the surrogate posterior and expected improvement at the round-6 and round-7 proposals of the flagship campaign (Figure S4), the post-campaign SEM/EDS phase identification of the indented region (Figure S5), and two optical frames recorded during the flagship campaign (Figure S6). Table S1 summarizes the literature search and hypothesis of each hardware campaign of the main study, Figure S7 gives the surrogate posterior and measured property maps of the flagship campaign, and Figures S8–S11 and Table S2 give the indent-level data, final surrogate posterior, round durations and site-planner decision log of the thin-film campaign (main text, Section 3.4). All data come from the same campaign logs, exported instrument records, and analysis scripts documented in the main text; apart from the post-campaign SEM/EDS characterization in Figure S5, no new measurements were performed for this supplement. Figures are numbered in the order they are first referenced below.

## Supplementary Results and Discussion

### SR1. Round-1 autonomous targeting workflow

Figure S1 walks through the imaging and targeting steps behind a single autonomous indent, using an early round from one of the rebuilt-architecture hardware campaigns as a representative example. Panel (a) shows the objective-ranked candidate targets the agent proposed from the round's segmented image before any site was selected for indentation: four candidates (T1–T4) are labeled directly on the micrograph together with the perception-pipeline class each was drawn from (phase center, grain boundary, pore/defect) and, where available, the estimated area fraction of the corresponding phase. Panel (b) shows the site the agent selected for indentation, a $2 \times 2$ array at 15 μm pitch, labeled 'test_01', together with the live indenter-axis marker used for the image-based arrival verification described in main-text Section 2.4. Panel (c) is the confirmation frame captured at the armed position immediately before the indent fires, and panel (d) is the post-indent frame at the same site, in which the small residual indent marks left by the array are visible near the crosshair.

Two instrument-status banners are visible in all four panels ('Field of View Cal Out of Normal Range' and '!! Single Engage option is enabled !!'). These are persistent on-screen notices from the instrument-control software rather than events specific to this round, and they are reproduced here unedited because they are part of the operating context in which the autonomous targeting decisions in panels (a) and (b) were made.

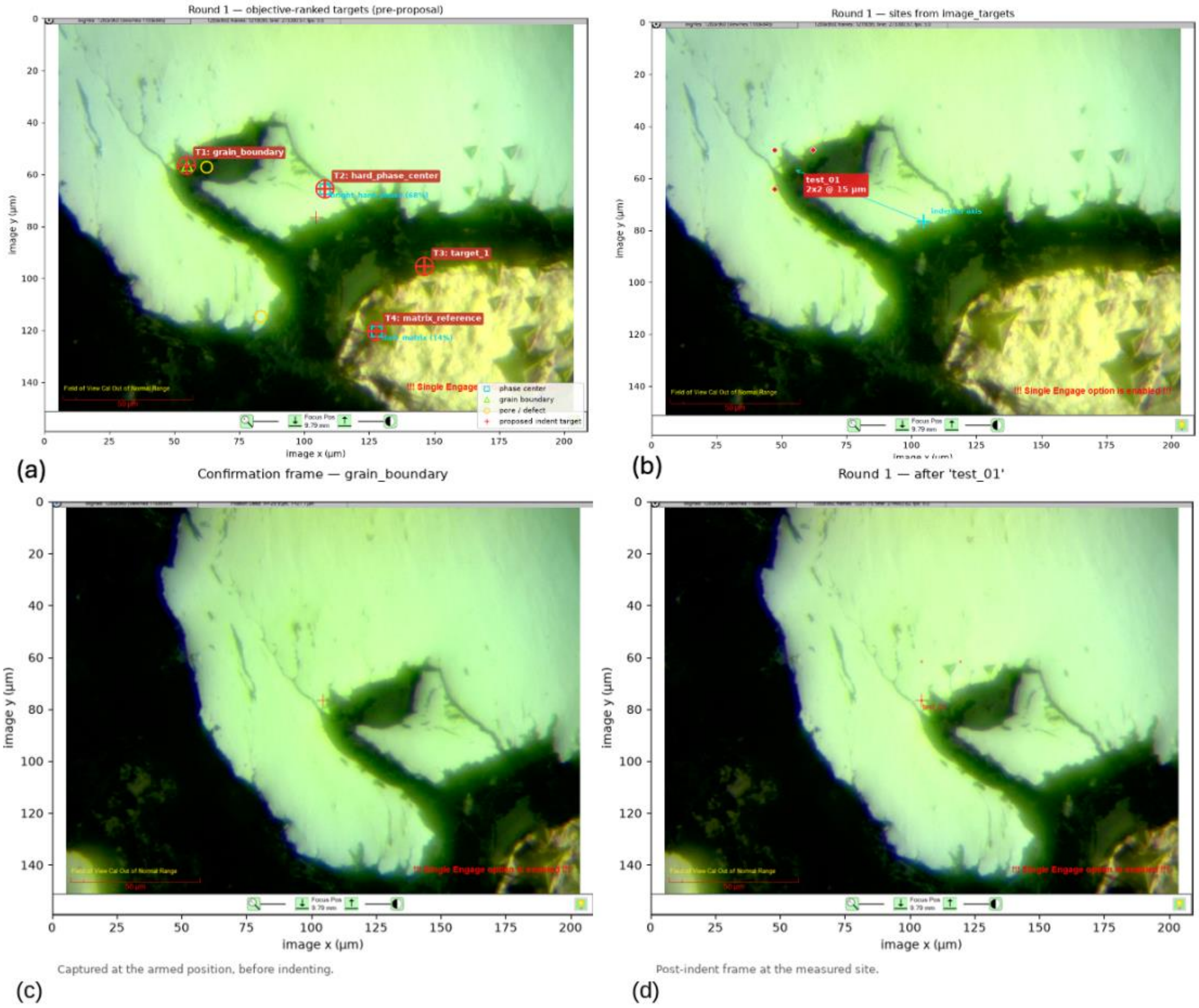

**Figure S1.** Autonomous site-selection and targeting workflow for a single round, captured directly from the instrument-control software. (a) Objective-ranked candidate targets (T1–T4) proposed from the round's segmented image, before site selection. (b) The committed indent array ('test_01', 2 × 2 at 15 μm pitch) with the live indenter-axis marker used for image-based arrival verification (main-text Section 2.4). (c) Confirmation frame captured at the armed position immediately before indenting. (d) Post-indent frame at the same site, showing the residual indent marks. The two red status banners are persistent instrument-software notices present throughout this session, not round-specific events.

## SR2. Round-7 objective-ranked targets

Figure S2 shows the objective-ranked candidate targets for round 7 of a rebuilt-architecture hardware campaign, in the same pre-proposal view as Figure S1a. In each round the agent takes a live optical frame from the instrument, classifies the microstructure into phases by contrast, and then finds candidate sites such as phase centers, grain boundaries and pores or defects. In this frame the segmentation returned two phases, a dark matrix (67% area fraction) and a bright hard phase (33%), and no pores or defects were detected (the legend entry is generic). Each candidate is scored against the campaign objective and the list is ranked. The agent proposed four targets that span the microstructure: one in the hard phase (T1, 'hard_phase_2', at about (45, 100) μm in image coordinates), one on a detected grain boundary (T3, 'grain_boundary', about (79, 116) μm), and two in the matrix (T2, 'target_2', about (105, 79) μm; T4, 'target_1', about (157, 95) μm, next to the matrix phase center). Spreading the targets this way lets one round sample each constituent and the interface between them. This overlay is what the human operator sees at the approval gate, before the stage moves or any indent is made. The hard-phase regions are overexposed (saturated white) under the illumination used, so their segmentation depends on intensity rather than surface texture. The text along the image border (resolution and frame counter, focus position of 9.79 mm, and the 'Single Engage' banner) is the instrument software's own overlay and is not part of the analysis.

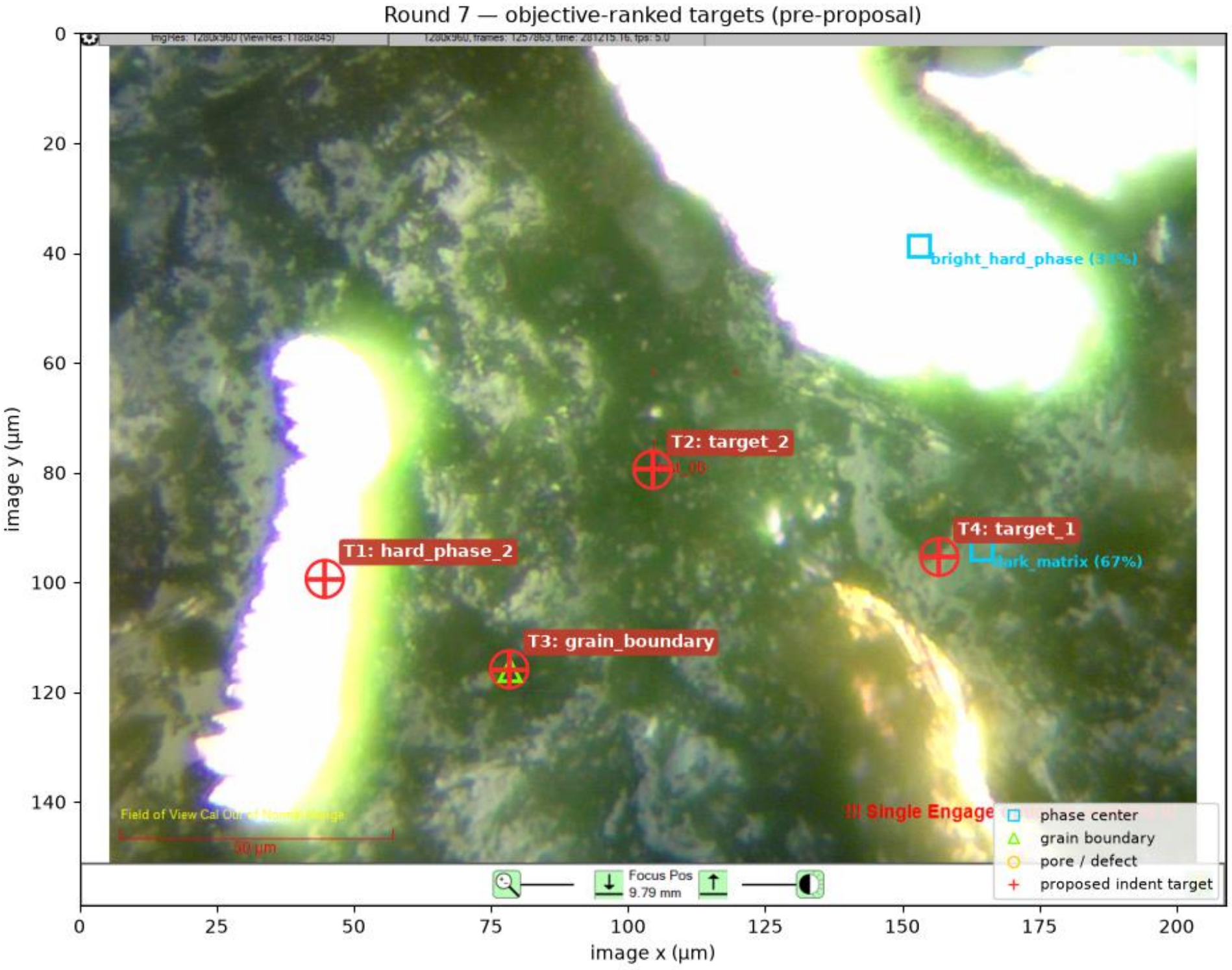

**Figure S2.** Objective-ranked indentation targets at the start of campaign round 7, before approval. Optical micrograph captured through the instrument optics (field of view about 205 × 150 μm; burned-in scale bar 50 μm), with axes in image coordinates (μm). The agent's segmentation divides the image into a dark matrix (67% area fraction) and a bright hard phase (33%). Cyan squares mark phase centers and the green triangle marks a detected grain boundary. Red crosshairs mark the four candidate targets (T1 to T4), ranked by the campaign objective: T1 on the hard phase, T3 on the grain boundary, and T2 and T4 in the matrix. No stage move or indent has occurred in this view.

## SR3. Evolution of the Bayesian-optimization posterior

Figure S3 shows the surrogate model's posterior mean (predicted objective score, panel a) and posterior standard deviation (model uncertainty, panel b) over the sampled search area at the end of three representative campaigns. White circles mark every site the campaign actually measured; the green star marks the best observed site. In all three campaigns, posterior uncertainty is lowest near measured sites and grows with distance from them. This is the expected behavior of a spatial surrogate, and it is what drives the expected-improvement acquisition function (main text, Section 2.5) to explore unmeasured regions of the search area as a campaign progresses. The posterior-mean scales differ several-fold between the three campaigns (compare the color bars), reflecting differences in each campaign's underlying objective-score scale rather than a common absolute quantity. Only the relative structure of the posterior within a given campaign is intended to be compared. In two campaigns (0806_160942 and 0811_111810), one measured site or the best-site marker lies just outside the plotted posterior area.

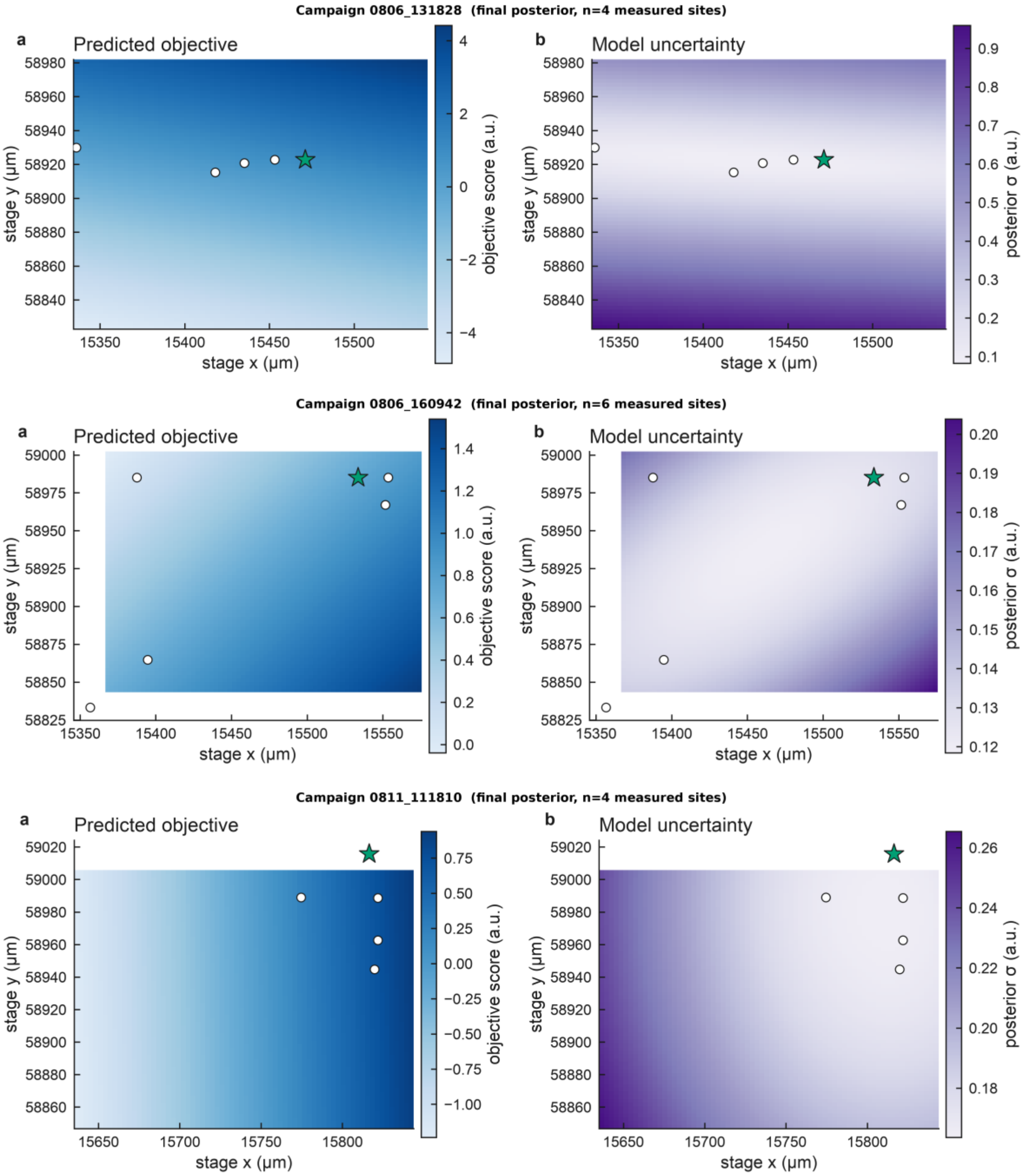

**Figure S3.** Bayesian-optimization posterior at the final round of three representative rebuilt-architecture hardware campaigns (0806_131828, $n = 4$ measured sites; 0806_160942, $n = 6$; 0811_111810, $n = 4$). (a) Posterior mean of the objective score over the sampled search area. (b) Posterior standard deviation. White circles: measured sites. Green star: best observed site. Color bar scales differ between campaigns and are not directly comparable across panels.

## SR4. Surrogate posterior at the round-6 and round-7 proposals

Figure S4 shows the Gaussian-process surrogate at the two relocation decisions of the flagship campaign (0818_162248) discussed in main-text Section 3.2. Panels (a–c) show the posterior mean of the weighted objective score, its uncertainty ($\sigma$) and the expected improvement when round 6 was proposed, fitted to the indents of rounds 1–5. Expected improvement was small everywhere (maximum about 0.0026) and highest in the lower part of the scanned region, away from the sampled clusters. Panels (d–f) show the same quantities when round 7 was proposed, after the low round-6 reading had been added to the fit. The posterior mean and the expected improvement now peak in the unvisited upper-left region, and the maximum expected improvement rose to about 0.04, more than an order of magnitude above its round-6 value. Round 7 was placed in that region and returned the campaign's highest hardness and modulus, on the Fe-rich phase identified in Figure S5.

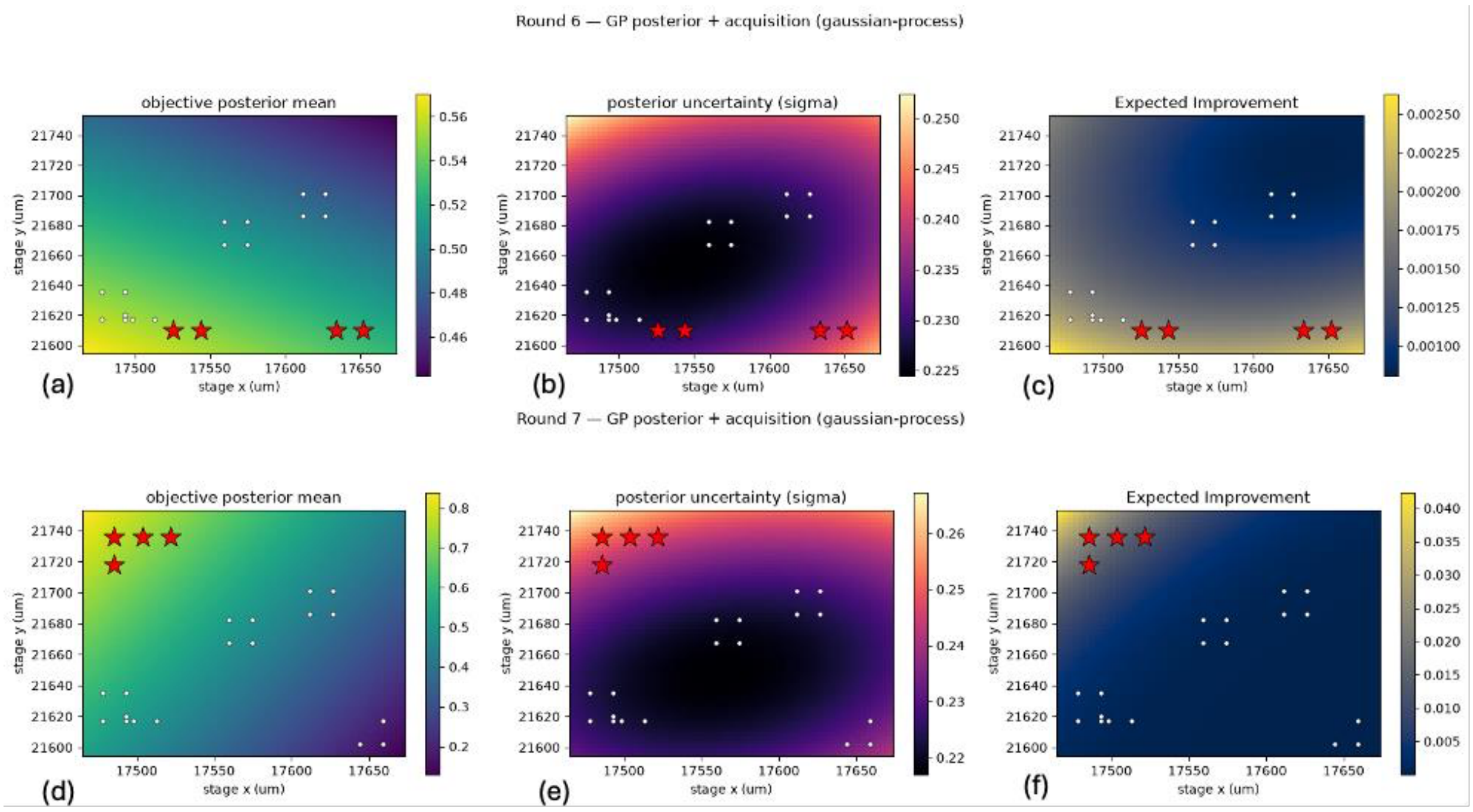

**Figure S4.** Gaussian-process surrogate of campaign 0818_162248 at the round-6 and round-7 proposals. (a) Posterior mean of the weighted objective score, (b) posterior uncertainty ($\sigma$) and (c) expected improvement when round 6 was proposed, fitted to the indents of rounds 1–5. (d–f) The same quantities when round 7 was proposed, after the round-6 reading was added to the fit. White dots mark measured indent positions; red stars mark the positions proposed for the next round. Stage coordinates in µm.

## SR5. Post-campaign SEM/EDS phase identification

Figure S5 shows a backscattered-electron (BSE) image and the corresponding energy-dispersive X-ray spectroscopy (EDS) elemental map of the region indented in the flagship campaign (0818_162248), acquired after the campaign. The map shows metallic particles embedded in a carbon-rich matrix (purple): large Fe-rich (steel) particles (orange-brown), Zn-rich particles (green), smaller Ni-rich particles (yellow), and fine Si- and Ca-bearing particles (pink and teal). The BSE image shows the same particles as smooth regions within a darker, textured matrix.

Each indent array of the flagship campaign was assigned to the phase on which it fell (main text, Section 2.10 and Table 2): rounds 1–2 on the carbon-rich matrix at its boundary with an Fe-rich phase, round 6 on the carbon-rich matrix, rounds 3–5 on a Zn-rich particle, and rounds 7–8 on an Fe-rich particle. The Fe-rich phase returned the campaign's highest hardness and modulus (4.28 ± 0.45 GPa and 189 ± 12 GPa in round 7), consistent with typical values for steel, while the carbon-rich matrix returned the lowest (0.39 GPa and 7 GPa in round 6, with only one of four indents valid). The map was acquired after the campaign and was not available to the agents, so the progression of site choices from the matrix and the Zn-rich particle to the Fe-rich phase was reached from the indentation measurements alone.

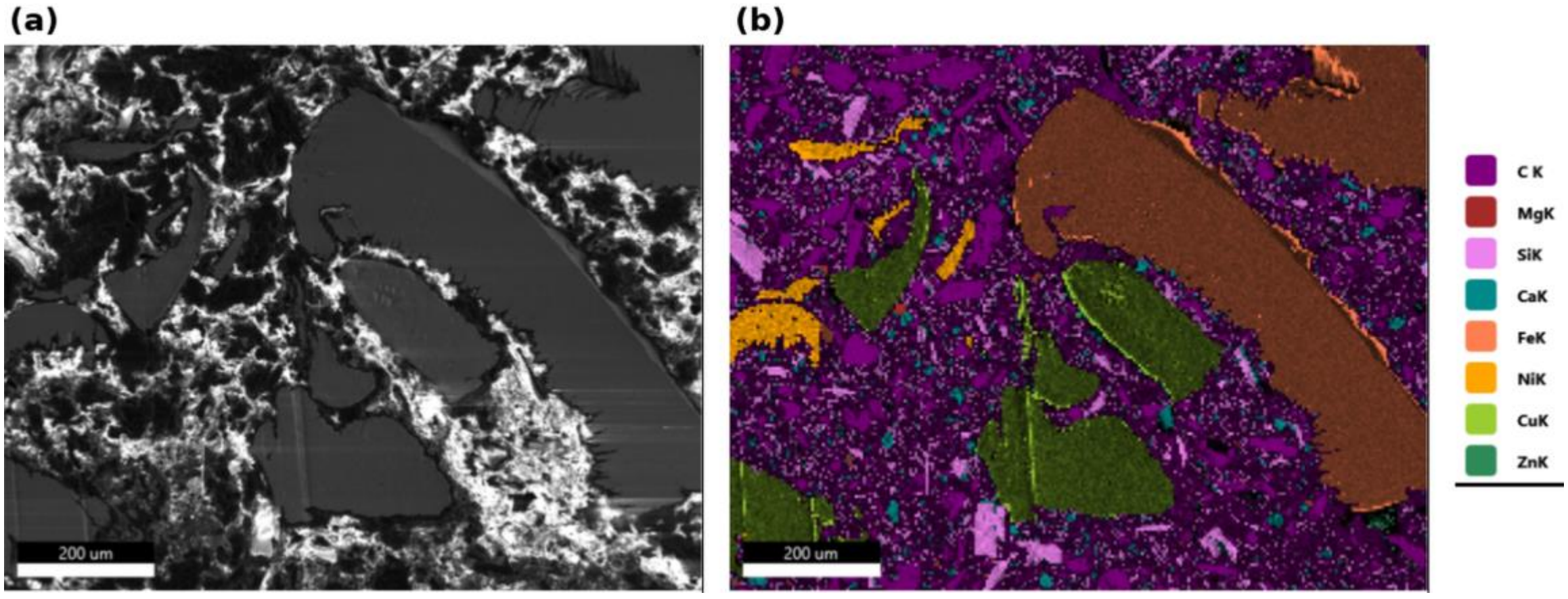

**Figure S5.** Post-campaign phase identification of the region indented in campaign 0818_162248. (a) Backscattered-electron image. (b) EDS elemental map with element legend (C K, Mg K, Si K, Ca K, Fe K, Ni K, Cu K, Zn K). Scale bars, 200 µm. The map was acquired after the campaign and was not available to the agents.

## SR6. Literature retrieval, hypotheses and critic verdicts

Table S1 lists, for each of the ten hardware campaigns, how the objective was compiled and the hypothesis presented to the operator at Gate 1. In every campaign the literature agent searched Crossref and arXiv and passed 20 records, each with a DOI, to the hypothesis agent. Because the seven rebuilt-architecture campaigns used the same search query, they share most of their sources (15 of 20 with the flagship campaign), and not every record was specific to this specimen. The flagship set, for example, also included papers on nitride semiconductors and polymer testing. The hypothesis was written by the language model in nine campaigns and by the fallback template in one (0804_155723), when the model was unavailable. In the flagship campaign, the hypothesis critic judged the hypothesis testable in both of its passes and noted that it should account for the phase region and pores found by the image analysis. In the other campaigns the critic verdicts were shown to the operator at the gate but were not saved in the logs.

After the campaign, we compared the flagship hypothesis with the measurements and the EDS map (Figure S5). Its main prediction holds if the highly reflective regions in the optical frame are the metallic particles identified by EDS: the Fe-rich particle gave the highest hardness and modulus (rounds 7–8), higher than the Zn-rich particle (rounds 3–5), the boundary arrays (rounds 1–2) and the carbon-rich matrix (round 6). Its second prediction, that pores lower the local hardness and modulus, was not tested because no array was placed on a pore. This comparison was made by the authors; the agents did not evaluate the hypothesis against the results.

**Table S1.** Objective compilation, literature search and hypothesis of the ten hardware campaigns, from the campaign logs. Each hypothesis is quoted from its first sentence.

| Campaign | Objective compiled by | Sources | Hypothesis by | Hypothesis (first sentence) |
| --- | --- | --- | --- | --- |
| 0717_214839 | LLM | 20 | LLM | Regions with finer grain sizes and higher phase contrast in the sputtered film will exhibit higher hardness and modulus compared to regions with larger grain sizes and lower phase contrast. |
| 0718_234430 | LLM | 20 | LLM | The regions with the highest hardness and elastic modulus will be found in the high-reflectivity phase, particularly near grain boundaries and away from pores. |
| 0719_115236 | LLM | 20 | LLM | Regions with finer grain sizes and specific alloying elements, particularly those in the darker phase regions and grain boundaries, will exhibit the highest hardness and elastic modulus. |

| Campaign | Objective compiled by | Sources | Hypothesis by | Hypothesis (first sentence) |
| --- | --- | --- | --- | --- |
| 0804_155723 | Fallback parser | 20 | Fallback template | We hypothesize spatially-varying hardness and modulus correlated with microstructure. |
| 0805_160842 | LLM | 20 | LLM | The darker phase in the microstructure will exhibit higher hardness and modulus compared to the brighter phase. |
| 0805_183123 | LLM | 20 | LLM | The bright regions in the microstructure, which cover 59% of the field of view, will exhibit higher hardness and modulus compared to the darker regions. |
| 0806_131828 | LLM | 20 | LLM | The bright regions in the steel combinatorial library, which likely have higher alloy content, will exhibit higher hardness and modulus values compared to the dark regions. |
| 0806_160942 | LLM | 20 | LLM | The hardness and modulus of the steel combinatorial library will be highest in regions with a high concentration of the bright phase and smaller grain sizes, and will be lower in regions with larger grain sizes and a higher concentration of the dark matrix phase. |
| 0811_111810 | LLM | 20 | LLM | The hardness and modulus of the steel combinatorial library will be highest in regions rich in the bright, high-reflectivity phase and at grain boundaries, while the lowest values will be observed in the dark matrix regions and near pores. |
| 0818_162248 (flagship) | LLM | 20 | LLM | The high-reflectivity phase region in the steel combinatorial library will exhibit higher hardness and modulus compared to the dark matrix and grain boundaries. |

## SR7. Optical frames of the search area

Figure S6 shows two live optical frames recorded by the image-analysis agent during the flagship campaign (0818_162248), cropped to the video panel. Panel (a) was recorded at the start of round 1 and is the frame from which the round-1 site was chosen. It shows smooth, highly reflective regions separated by the dark matrix; the indents visible in it are from earlier campaigns. Panel (b) was recorded at the start of round 9 and shows the eight indents of the round-7 and round-8 arrays (2 × 2, 15 µm pitch) on a smooth particle that EDS later identified as Fe-rich (Figure S5). The other indents in this frame are not labeled.

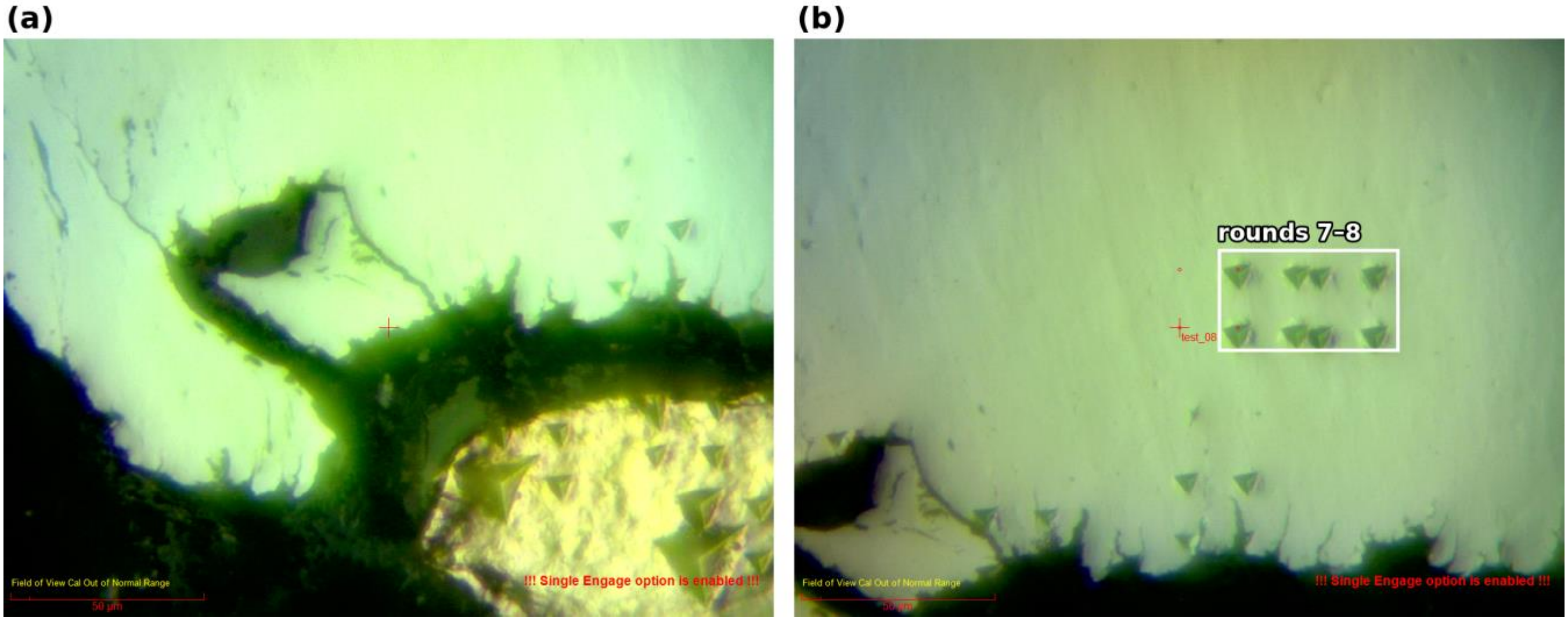

**Figure S6.** Live optical frames recorded by the image-analysis agent during campaign 0818_162248, cropped to the video panel (scale bar, 50 µm). (a) Start of round 1; all indents visible in this frame predate the campaign. (b) Start of round 9, with the round-7 and round-8 arrays outlined. The red banners are standard instrument-software notices (see Figure S1).

## SR8. Acquisition paths of the rebuilt-architecture campaigns

For the seven rebuilt-architecture hardware campaigns as a whole, the extraction summary classifies 53 of 66 indent records as export-path records and 13 as fallback records; one fallback array yielded a property value (main text, Section 2.7).

## SR9. Surrogate posterior and measured property maps of the flagship campaign

Figure S7 shows the final Gaussian-process posterior and the measured property maps of the flagship campaign (0818_162248) after round 8, referred to in main-text Section 3.2. Because the surrogate’s length-scale bounds were applied in standardized coordinates (main text, Section 2.5), the posterior describes a smooth, largely first-order trend across the search window and does not resolve the boundaries between phases; the measured values in panels (e) and (f), and in main-text Figure 5, are the primary data.

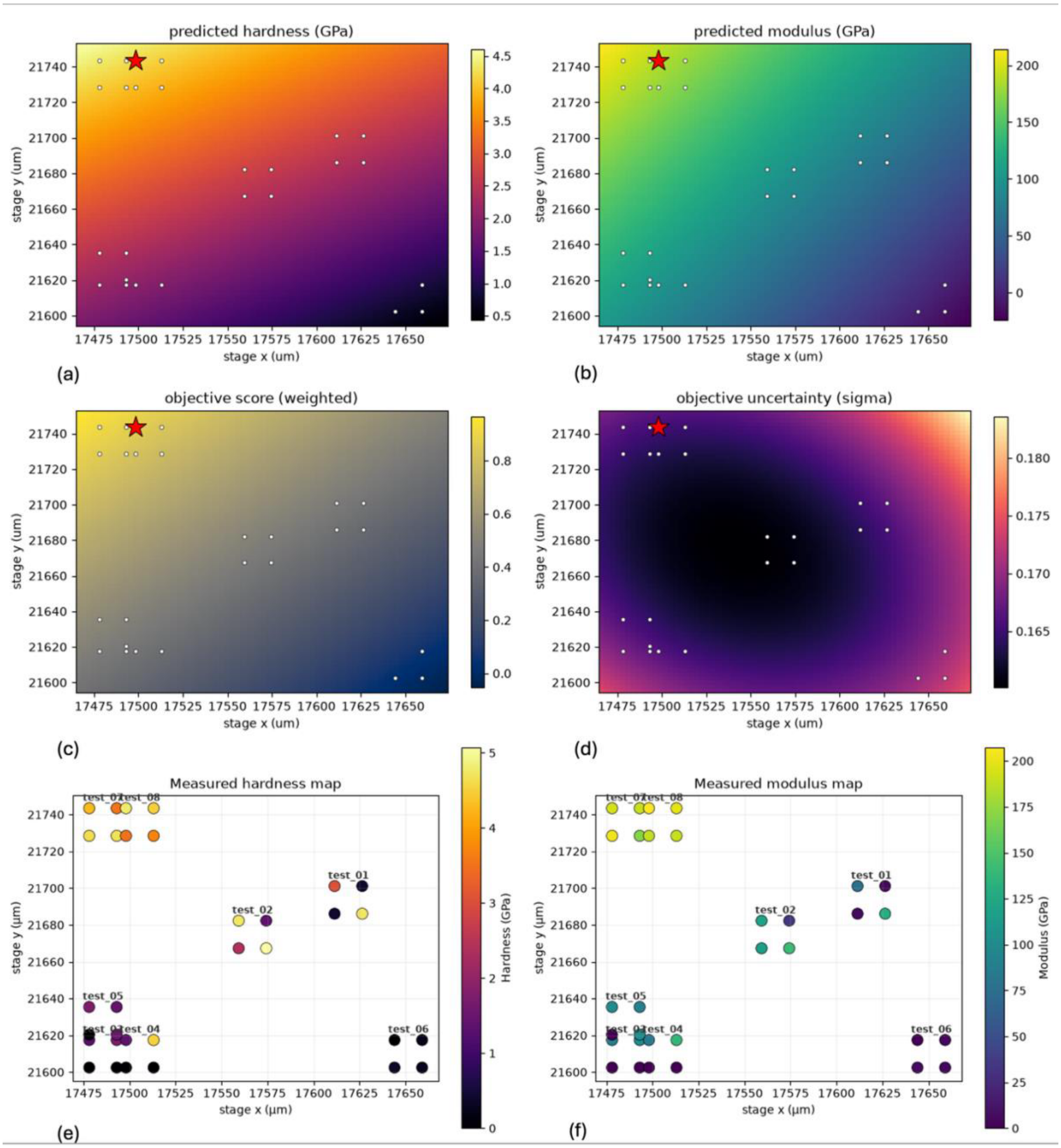

**Figure S7.** Surrogate posterior and measured properties of campaign 0818_162248 (2 × 2 arrays) after round 8. (a) Predicted hardness and (b) predicted modulus from the final Gaussian-process posterior, fitted to the valid indents of rounds 1–8; (c) the weighted objective score derived from them and (d) its posterior

uncertainty (σ, in normalized score units). White dots mark measured indent positions and the star marks the best identified site. (e) Measured hardness and (f) measured modulus of each indent, labeled by round (test_01 to test_08), in stage coordinates (µm); indents that failed validation (zero-reported tests in the instrument’s own results files) are plotted at zero. Panels (a)–(d) show a smooth trend across the search window, not a phase-resolved map (main text, Section 2.5). The surrogate states at the round-6 and round-7 proposals are shown in Figure S4, and the post-campaign SEM/EDS phase identification of this region in Figure S5. All data are hardware measurements.

## SR10. Thin-film campaign: site-planner log, indent-level data, surrogate and round durations

This section collects supporting data for the thin-film campaign (1108_205721) described in main-text Section 3.4: the site-planner decision log (Table S2), the load–displacement curves (Figure S8), hardness and modulus as a function of depth (Figure S9), the final surrogate posterior (Figure S10) and the duration of each round (Figure S11). The campaign used one 2 × 2 array per round at 15 µm spacing and a 200 nm target depth inside a 5 × 5 mm working area, and all 40 indents returned valid vendor-exported values. In the five coverage rounds the planner’s own choices coincided with the first-ranked point of the surrogate’s coverage advice; in round 6 it consulted the surrogate and accepted its first-ranked site; in rounds 7–10 it chose sites away from the surrogate’s first-ranked site (Table S2).

Control path. In this campaign the agent stack ran on a separate workstation and reached the instrument over the laboratory network. The allow-listed command layer described in main-text Section 2.1 was exposed as a device server built on Tango Controls (A. Götz et al., TANGO a CORBA based control system, in Proc. 9th Int. Conf. on Accelerator and Large Experimental Physics Control Systems (ICALEPCS’03), Gyeongju, Korea, 2003, paper MP705), an open-source control framework widely used at accelerator and synchrotron facilities; the server was built with PyTango, the framework's Python binding. The device server runs on the instrument computer and, like the local command server used in the other campaigns, operates the vendor InView application through its user interface; no vendor programming interface was used. The connection check run before the campaign reported that the InView backend was connected, with a round-trip latency of 135 ms. Stage readback after each move agreed with the commanded position to within 0.04 µm.

**Table S2.** Site-planner decision log of the thin-film campaign (1108_205721), from the site-choice records of the campaign journal. Coordinates are stage positions (µm). In coverage rounds the surrogate ranks points by their distance from earlier indents weighted by its uncertainty; in discovery rounds by expected improvement (upper confidence bound when expected improvement is flat). Reasons are quoted from the planner’s output. H and E are mean ± sample standard deviation of four indents.

| Round | Phase | Planner mode | Chosen site (µm) | Surrogate’s first-ranked site (µm) | Planner’s stated reason | H (GPa) | E (GPa) |
| --- | --- | --- | --- | --- | --- | --- | --- |
| 1 | coverage | self | (17045, 60820) | (17045, 60820) | Central location for balanced initial exploration | 2.92 ± 0.24 | 65.3 ± 3.5 |
| 2 | coverage | self | (19545, 58320) | (19545, 58320) | Farthest from existing indents, ensures broad coverage. | 2.38 ± 0.73 | 58.8 ± 9.4 |
| 3 | coverage | self | (14712, 58320) | (14712, 58320) | Furthest from any existing indent, ensuring broad coverage. | 3.07 ± 0.49 | 68.0 ± 6.3 |
| 4 | coverage | self | (19545, 63153) | (19545, 63153) | Furthest from any measured site, ensuring broad coverage. | 2.45 ± 1.09 | 58.5 ± 14.0 |
| 5 | coverage | self | (14712, 63153) | (14712, 63153) | Furthest from any existing indent, ensuring broad coverage. | 2.77 ± 1.29 | 88.0 ± 27.1 |
| 6 | discovery | consulted surrogate; accepted | (14712, 62986) | (14712, 62986) | Highest predicted modulus and hardness, close to existing data for validation. | 3.37 ± 1.03 | 90.2 ± 18.2 |
| 7 | discovery | self | (17045, 63153) | (14879, 63153) | Near the highest modulus site, unexplored region. | 3.16 ± 0.30 | 69.4 ± 2.7 |
| 8 | discovery | self | (14712, 60653) | (14712, 62820) | Close to highest modulus region, potentially unexplored high-value area. | 3.22 ± 0.30 | 71.7 ± 1.9 |
| 9 | discovery | self | (14712, 61419) | (14879, 63153) | Near highest H and E values, exploring further. | 3.18 ± 0.33 | 69.2 ± 3.5 |
| 10 | discovery | self | (14712, 61242) | (14879, 63153) | Near the highest modulus region, exploring further. | 3.06 ± 0.24 | 69.5 ± 4.1 |

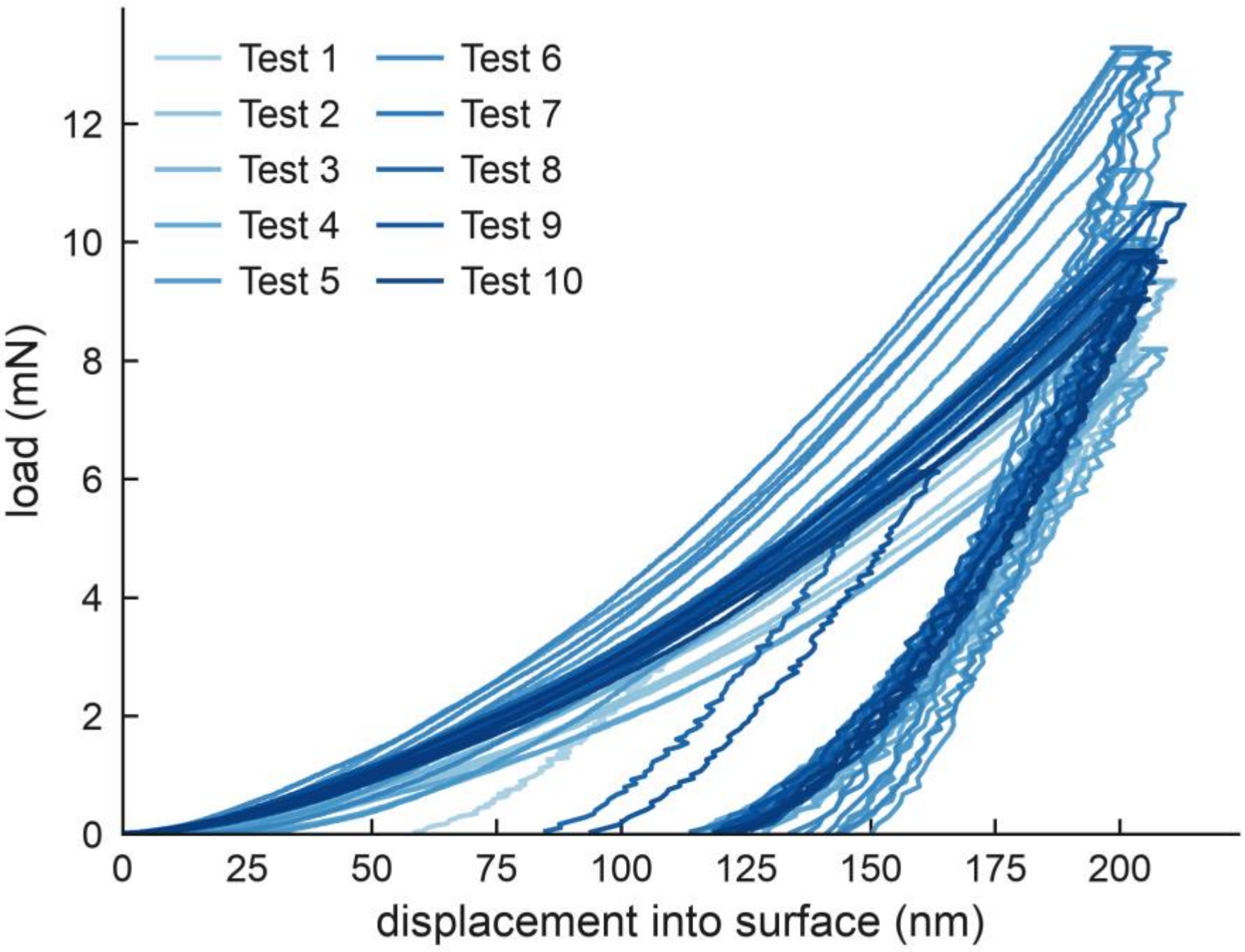

**Figure S8.** Load–displacement curves of all 40 indents of the thin-film campaign (1108_205721), colored by test (test n is round n).

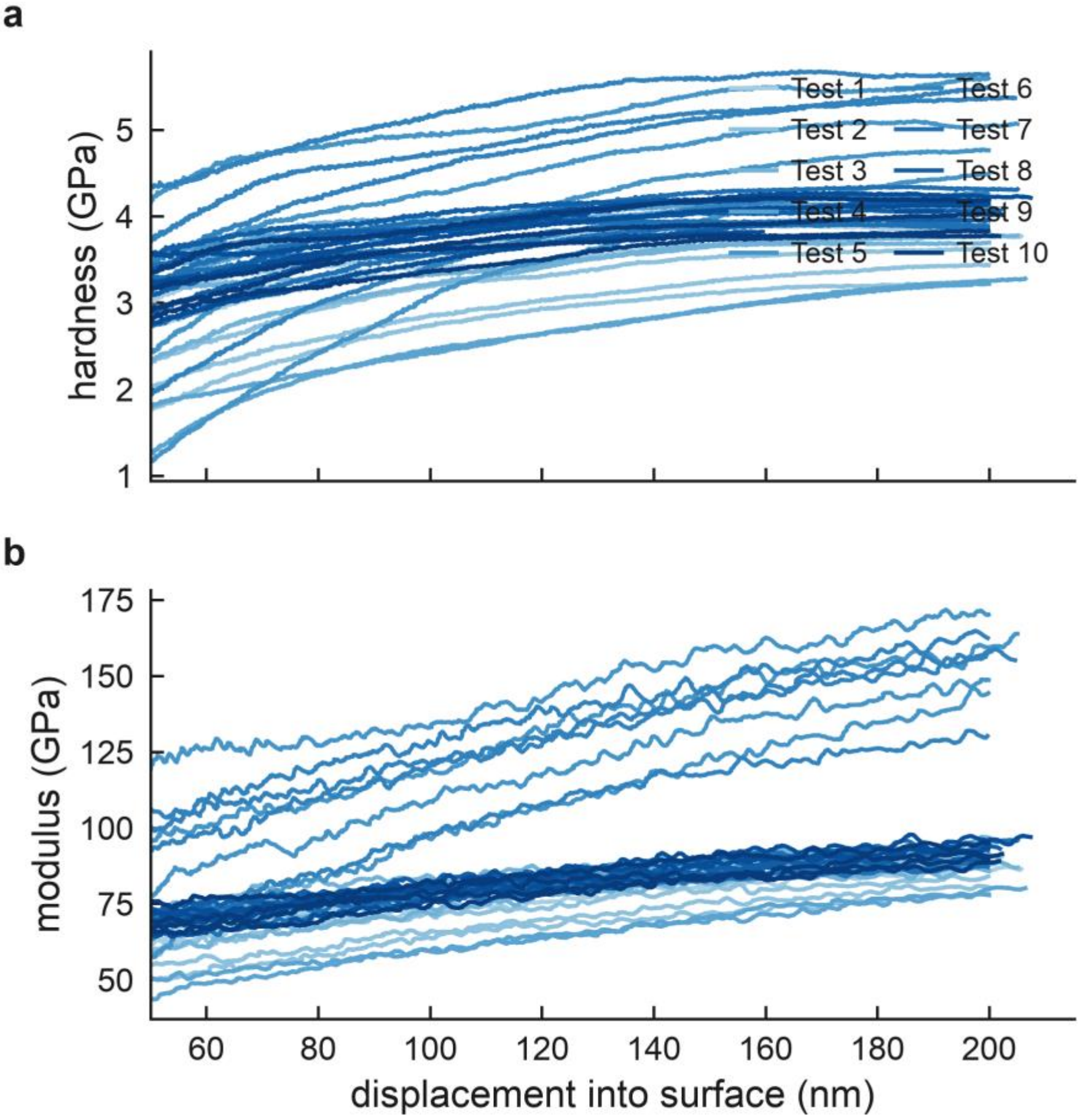

**Figure S9.** (a) Hardness and (b) modulus as a function of displacement into the surface for all 40 indents of the thin-film campaign, colored by test as in Figure S8.

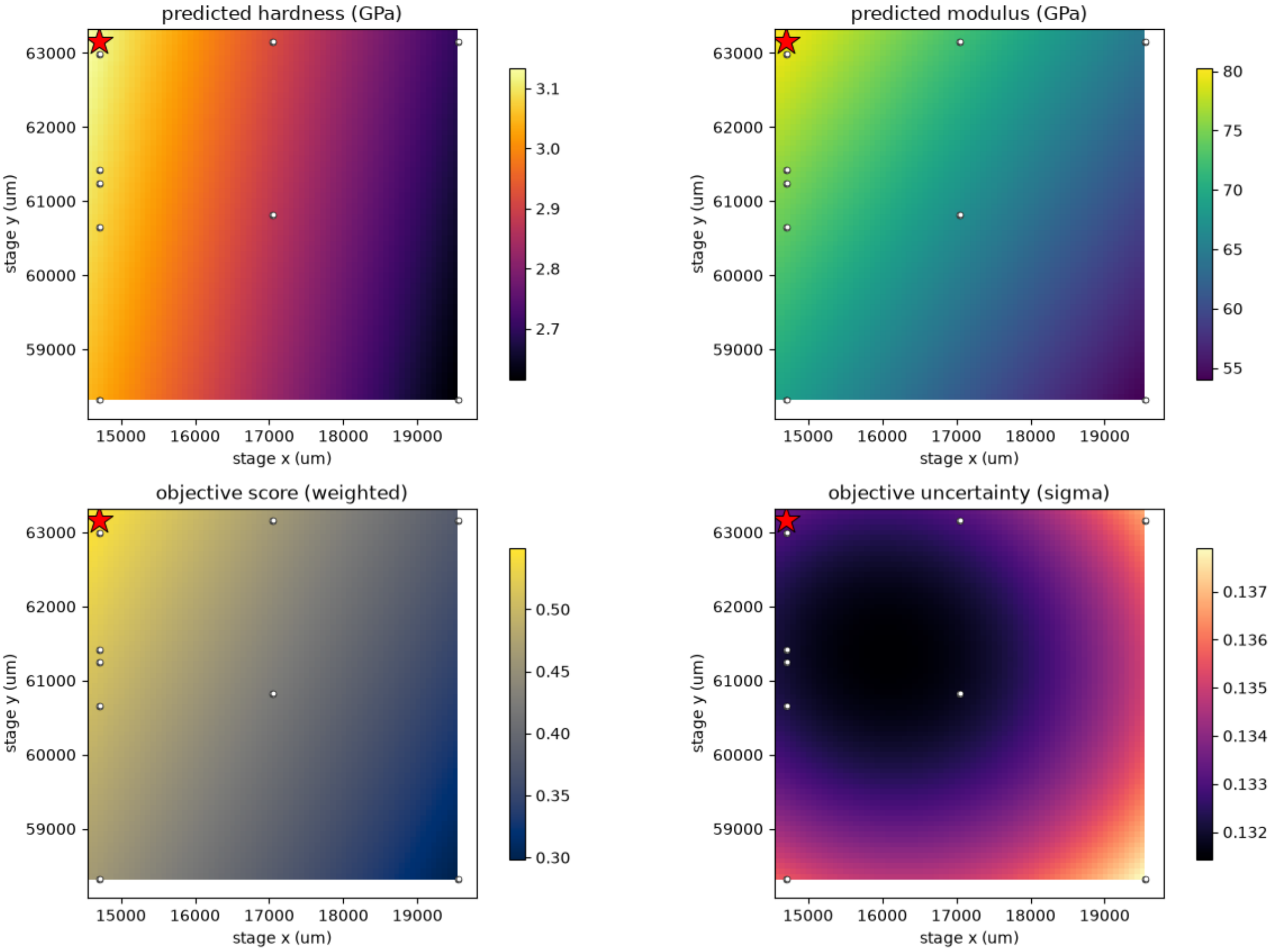

**Figure S10.** Final Gaussian-process posterior of the thin-film campaign after 40 indents, in stage coordinates (µm): predicted hardness (top left), predicted modulus (top right), weighted objective score (bottom left) and its uncertainty (bottom right). White dots mark indent positions and the star marks the highest single-indent value. As in the flagship campaign (Figure S7), the posterior is a smooth trend across the working area, and its maximum expected improvement was zero from round 5 onward.

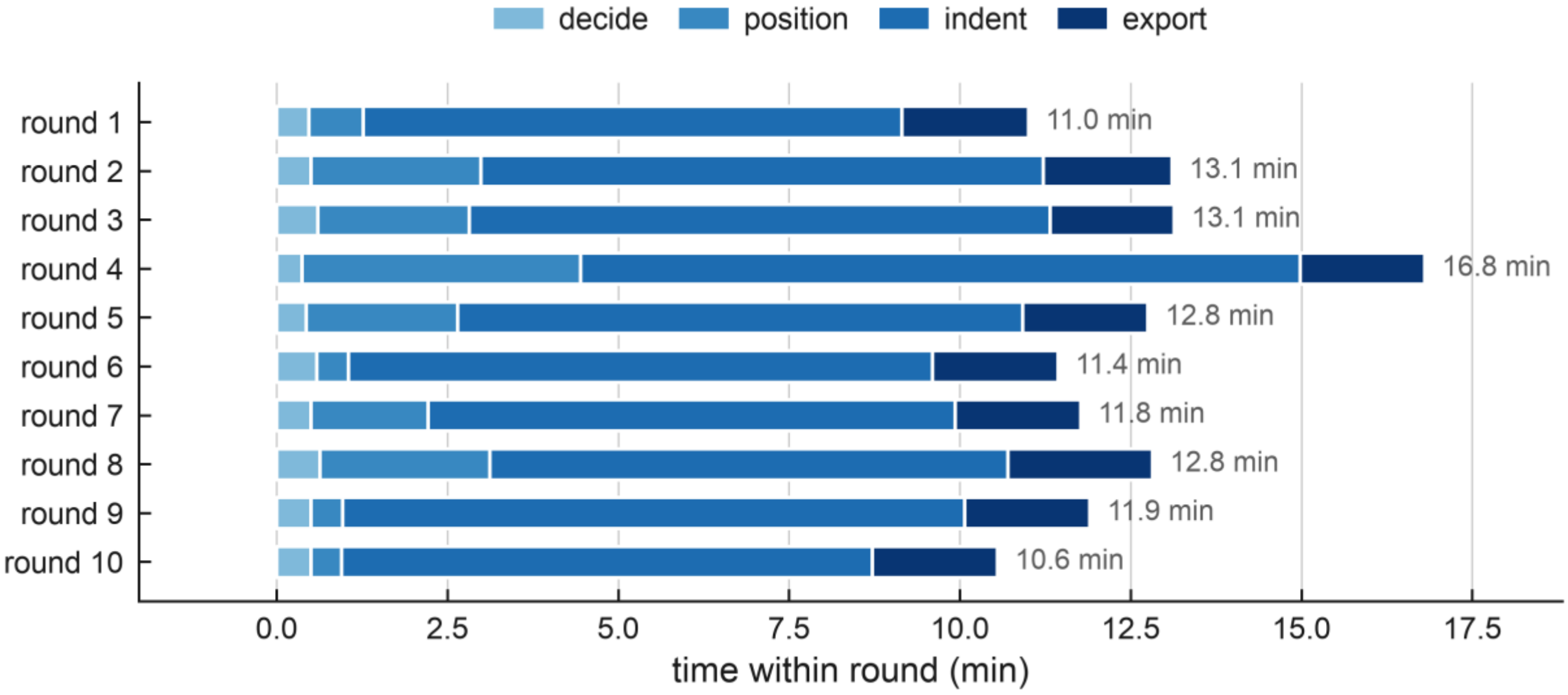

**Figure S11.** Duration of each round of the thin-film campaign, split into decision, positioning, indentation and export (10.6–16.8 min per round). Rounds are shorter than in the flagship campaign (main-text Figure 4) mainly because the indents were about five times shallower (200 nm against about 1 µm), so the difference is not a measure of the network control path.